%% file: main.tex
\documentclass[]{rsi-galaxy}

\usepackage{microtype}
\usepackage{graphicx}
\usepackage{csquotes}
\usepackage{afterpage}

\usepackage{amsmath}
\usepackage{amssymb}
\usepackage{mathtools}
\usepackage{amsthm}
\usepackage{xspace}
\usepackage{colortbl}
\usepackage{multirow}
\usepackage{tabularx}
\usepackage{enumitem}
\usepackage{wrapfig}
\usepackage{nicefrac}

\setlist[itemize]{label=\textcolor{GalaxyPurple}{\textbullet}}

\hypersetup{
  pdftitle={RSI-Galaxy: Evolve, Scale and Internalize Harness for General Agents},
  pdfauthor={Yingxin Li, Mingqiao Liu, Kaiyu Jiang, Yiyang Fan, Muxi Diao, Lele Yang, Chunyang Li, Xikai Liu, Xiaohui Chen, Bin Wen, Tingting Gao},
  pdfsubject={Agent Harness Evolution, Harness Scaling, Model Context Protocol (MCP), and Train-Time Harness Distillation},
  pdfkeywords={RSI-Galaxy; Recursive Self-Improvement; LLM Agents; General Agents; Agent Harness; Agent Scaffold; Automated Harness Optimization; Context Engineering; Harness Evolution; Per-Task Harness Evolution; Test-Time Adaptation; Harness Scaling; Environment Scaling; Model Context Protocol (MCP); Tool Synthesis; Harness Internalization; Harness Distillation; Hard-Case Mining; Tool-Use Agents}
}

\title{\raisebox{-0.18em}{\includegraphics[height=1.08em]{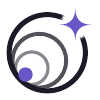}}\hspace{0.26em}\textcolor{GalaxyDeep}{RSI-Galaxy}: Evolve, Scale and Internalize\\ Harness for General Agents}
\headertext{RSI-Galaxy: Evolve, Scale and Internalize Harness for General Agents}

\author{Yingxin Li}
\author{Mingqiao Liu}
\author[\dagger]{Kaiyu Jiang}
\author{Yiyang Fan}
\author{Muxi Diao}
\author{Lele Yang}
\authorbreak
\author{Chunyang Li}
\author{Xikai Liu}
\author{Xiaohui Chen}
\author[\ddagger]{Bin Wen}
\author{Tingting Gao}
\affiliation{KlingAI Research}

\abstract{\input{sections/abstract}}

\begin{document}

\maketitle
\blfootnote{$^{\dagger}$Project leader.\quad $^{\ddagger}$Corresponding author (\email{wenbin@kling.ai}).}

\noindent
\begin{minipage}{\linewidth}
  \centering
  \includegraphics[width=\linewidth]{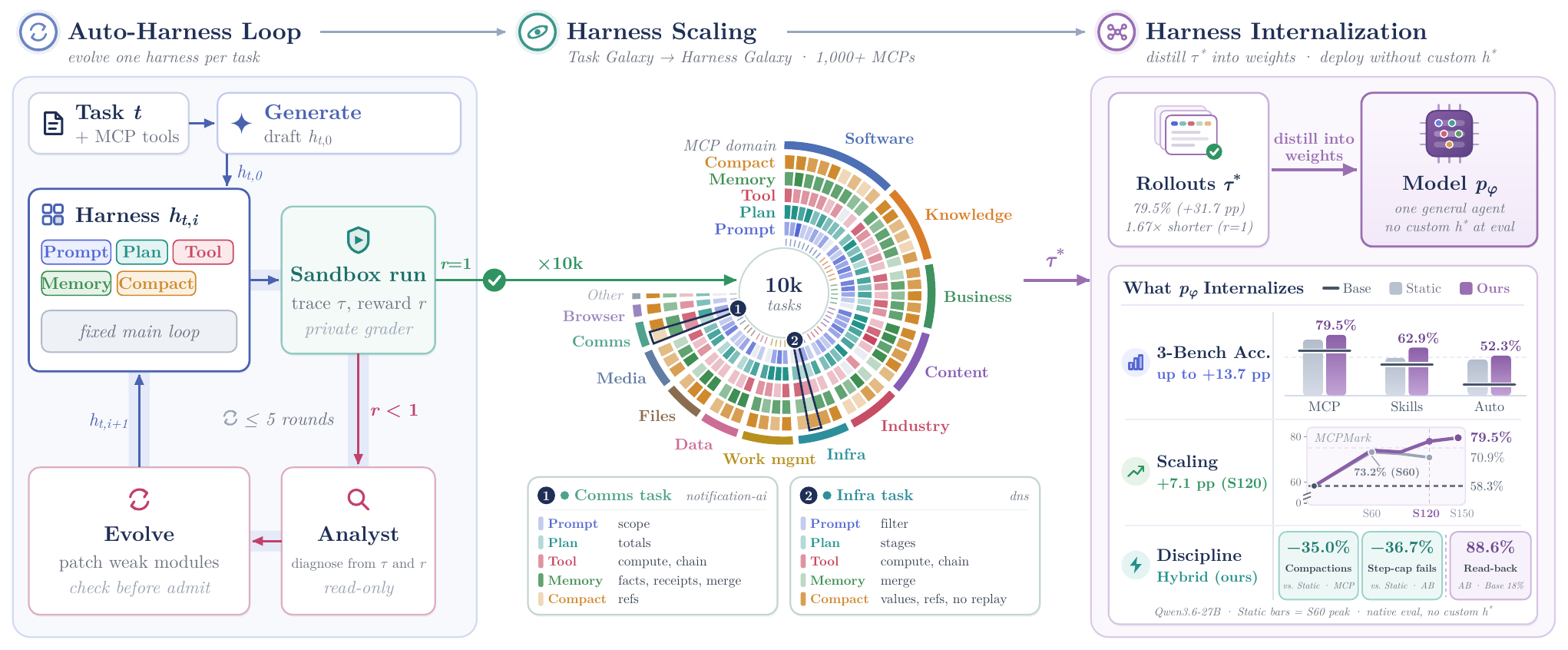}
  \vspace{-9pt}
  \captionsetup{hypcap=false}
  \captionof{figure}{\textbf{Overview of RSI-Galaxy.} \textbf{Left (Evolve):} Per-task evolution of five policy modules atop a Fixed Main Loop under private-grader isolation. \textbf{Center (Scale):} Scaling across $10{,}000+$ tasks and $1{,}000+$ MCPs builds a diverse Harness Galaxy. \textbf{Right (Internalize):} Evolved trajectories $\tau^*$ distill harness skills into one general model $p_\phi$ deployed without custom $h^*$, lifting accuracy, scaling, and discipline.}
  \label{fig:overview}
\end{minipage}

\clearpage

\input{sections/introduction}
\clearpage
\input{sections/related-work}
\clearpage
\input{sections/method}
\input{sections/experiments}
\input{sections/conclusion}

\vspace{6pt}
\setlength{\bibsep}{2.5pt plus 0.4pt}
\bibliographystyle{plainnat}
\bibliography{references}

\clearpage
\beginappendix
\input{sections/appendix}

\end{document}

%% file: sections/abstract.tex
Reliable execution of long-horizon LLM agents in complex tool-use environments depends decisively on the surrounding \textbf{agent harness}---the scaffold governing prompts, planning, tools, memory, and context engineering. Prior automated harness optimization either evolves one shared scaffold over a fixed benchmark---compromising across workflows---or samples from a finite, hand-authored pool. We address this in \textbf{RSI-Galaxy} (Evolve, Scale and Internalize Harness for General Agents), a recursive self-improvement framework unifying three coupled stages. First, \textbf{Evolve} pins invariant mechanics in a plug-and-play Fixed Main Loop (Codex, Claude Code, DeepSeek Harness, Pi, ReAct) and optimizes five selectively activated modules---Prompt, Plan, Tool (executable helper synthesis), Memory, and Compact---per task via a bounded Generate $\to$ Analyze $\to$ Evolve loop under preflight checks and five-stage scalar-only sandbox isolation. Second, \textbf{Scale} aggregates $1{,}000+$ open-source Model Context Protocol (MCP) services into the verifiable \textbf{RSI-Task Galaxy} ($10{,}000+$ tasks) and grows a combinatorially diverse \textbf{RSI-Harness Galaxy}. Third, \textbf{Internalize} performs train-time harness distillation, converting diverse, high-efficiency passing traces---including hard cases unreachable by static retries---into one general agent via supervised fine-tuning. At test time on DeepSeek-V4.1-Flash-1017, plug-and-play evolution atop ReAct lifts AutomationBench (\gain{$+6.33$}\,pp), MCPMark Verified (\gain{$+5.51$}\,pp), and SkillsBench (\gain{$+4.79$}\,pp), and reproduces gains on Codex (avg.\ \gain{$+4.48$}\,pp), concentrated on non-Easy tasks. At collection scale, bounded evolution lifts training-pool coverage from $52.4\%$ at $h_0$ to \gain{$79.5\%$} (\gain{$+27.1$}\,pp across $h_1$--$h_5$, vs.\ $47.8\%$ for static harness pass@4; \gain{$65.4\%$} on $0/4$ hard cases), cutting median turns $1.67\times$ ($40 \to 24$) and SFT length ($155.9\text{k} \to 126.6\text{k}$). Internalized into Qwen3.6-27B, task-by-harness scaling beats Static Pass@4 across all three benchmarks---MCPMark \gain{$79.53$} (vs.\ $73.23$), AutomationBench \gain{$52.33$} (vs.\ $47.17$), and SkillsBench \gain{$62.92$} (vs.\ $49.26$; avg.\ \gain{$64.93$} vs.\ $56.55$)---under native harnesses.

%% file: sections/introduction.tex
\section{Introduction}
\label{sec:intro}

Frontier foundation models have attained strong competence in multi-step reasoning, code generation, and interactive tool use~\citep{deepseek2025r1,yang2025qwen3}. Yet turning parametric intelligence into reliable long-horizon LLM agents depends decisively on the surrounding \textbf{agent harness}---the execution scaffold governing system instructions, planning discipline, auxiliary tools, working-state memory, and context engineering~\citep{yang2024sweagent,wang2024codeact}. Leading laboratories and open-source communities have consequently engineered flagship production harnesses such as Claude Code, Codex CLI, Gemini CLI, Kimi Code, OpenHands~\citep{wang2025openhands}, and Pi. Crucially, however, real-world tasks impose conflicting harness demands: an investigative multi-page workflow requires disciplined state persistence and lossless progress summaries; a high-stakes operational task demands strict mutation boundaries and pre-handoff completion checks; whereas a short, tightly scoped task suffers unnecessary latency when encumbered by heavyweight planning or compaction overhead. Any single static scaffold must compromise across these incompatible trade-offs.

To move beyond manual scaffold engineering, recent work pursues automated harness optimization along three complementary axes. The first, \textbf{Harness Evolution}, treats the harness as an evolvable software artifact---automatically refining prompts, control workflows, memory protocols, or synthesized helper tools around a fixed backbone for test-time adaptation and execution reliability~\citep{lee2026metaharness,lin2026ahe,zhang2026selfharness,liu2026searchevo}. The second, \textbf{Harness Scaling}, exposes models to diverse scaffold configurations during agentic post-training so tool-use skills transfer across deployment interfaces rather than collapsing onto one wrapper convention~\citep{kimi2026k3,le2026multiharness,bai2026harnessscaling}. The third, \textbf{Harness Internalization} (or harness distillation), distills scaffold-level execution policies back into model parameters so gains persist when custom wrappers are removed at inference time~\citep{ye2026harnesszero,su2026coevorsi,wei2026selfhpo}.

Despite rapid advances, each line of work faces a clear structural ceiling when pursued in isolation. Most benchmark-level Harness Evolution methods~\citep{lee2026metaharness,lin2026ahe,pan2026rho,zhang2026selfharness,darwin2026harnessx,zhang2026darwinx,liu2026searchevo} optimize a shared scaffold (or compact benchmark-level population) over a fixed split; a scaffold tuned to one task distribution transfers poorly when workflow horizons, tool granularities, or operational constraints shift, and most evolution frameworks bind tightly to bespoke runtimes rather than plugging into mainstream production harnesses. Existing Harness Scaling pipelines such as Kimi~K3~\citep{kimi2026k3} and factorized harness scaling~\citep{bai2026harnessscaling} demonstrate clear cross-harness robustness, yet remain restricted to a \textbf{finite, hand-authored pool} of scaffold configurations covering only a small fraction of real-world workflow diversity. Meanwhile, Harness Internalization lacks a scalable engine capable of systematically harvesting diverse, high-signal hard-case demonstrations across thousands of heterogeneous, real-world tool-use environments.

This tension motivates our central question: \textbf{Can we evolve a dedicated harness for each task, scale this across thousands of environments to solve hard cases, and internalize the resulting behaviors into one general agent without task-specific scaffolds?} Pushing task-specificity to its extreme unifies test-time specialization with train-time generalization. At test time, tailoring a dedicated harness aligns execution policies directly with each task's horizon, tool granularity, state-retention demands, and mutation boundaries---breaking the forced trade-off that compresses incompatible workflows into one rigid scaffold. At train time, scaling independent per-task evolution across thousands of heterogeneous tasks converts task diversity into combinatorial harness diversity and recovers valid passing trajectories on hard cases where static retries fail, providing a controlled substrate to test whether distilling these trajectories into a single student model improves general-agent performance under standard deployment harnesses.

Grounded in this thesis, we present \textbf{RSI-Galaxy} (Evolve, Scale and Internalize Harness for General Agents), a recursive self-improvement framework linking per-task scaffold specialization to general-agent post-training through three tightly coupled stages (\Cref{fig:overview}):
\begin{itemize}[leftmargin=1.4em,itemsep=5pt,topsep=2pt]
    \item \textbf{Evolve: Modular Task-Specific Harness Evolution.} Rather than building another isolated runtime, RSI-Galaxy keeps invariant execution mechanics inside a thin Fixed Main Loop that plugs via lightweight adapters into mainstream runtimes (Codex, Claude Code, DeepSeek Harness, Pi, and ReAct~\citep{yao2023react}), and exposes five selectively activated policy modules: Prompt, Plan, Tool (synthesizing executable helpers with preflight tests), Memory, and Compact. For each task, a bounded three-role CLI loop (Generator, Analyst, and Evolver) drafts and iteratively refines only the needed modules with in-session Check-as-You-Build validation. Five-stage sandbox isolation seals private graders and reference solutions inside the scoring vault, returning only a scalar outcome reward so diagnosis relies strictly on public execution traces (\Cref{sec:method-loop}).
    \item \textbf{Scale: From Task Galaxy to Combinatorial Harness Galaxy.} Evolving thousands of harnesses on a homogeneous benchmark produces repetitive templates rather than genuine behavioral scaling. RSI-Galaxy therefore aggregates $1{,}000+$ open-source Model Context Protocol (MCP) services spanning broad domains and operation types into a verifiable heterogeneous RSI-Task Galaxy of $10{,}000+$ tasks, running independent per-task evolution chains in parallel to grow a combinatorially diverse RSI-Harness Galaxy that breaks the finite hand-authored scaffold ceiling of prior Harness Scaling pipelines (\Cref{sec:method-galaxy}).
    \item \textbf{Internalize: Train-Time Harness Internalization.} To turn per-task specialization into general-agent competence, RSI-Galaxy harvests full-score demonstrations across the Task~$\times$~Harness Galaxy---combining broad behavioral diversity, better task-tailored execution, higher execution efficiency, and hard-case coverage inaccessible to static retries---and distills them via SFT into one general agent, strengthening both capability and cross-benchmark generalization (\Cref{sec:method-internalization}).
\end{itemize}

We validate RSI-Galaxy across two complementary tracks (\Cref{sec:experiments}). In the \textbf{test-time track} (\Cref{sec:exp-track-a}), plug-and-play evolution directly atop unmodified ReAct and Codex base harnesses improves all six harness--benchmark pairs across AutomationBench~\citep{shepard2026automationbench}, MCPMark Verified~\citep{wu2025mcpmark}, and SkillsBench~\citep{li2026skillsbench}---lifting the three-benchmark average by \gain{$+5.55$}\,pp on ReAct ($73.55\% \to 79.10\%$) and \gain{$+4.48$}\,pp on Codex ($71.68\% \to 76.15\%$), with the largest gains on non-Easy workflows; moreover, frozen ReAct harnesses transfer zero-shot to unseen GLM-5.3-Flash and Qwen4-35B-A3B backbones, lifting all six model--benchmark pairs (three-benchmark avg.\ \gain{$+5.89$}\,pp and \gain{$+7.42$}\,pp). In the \textbf{train-time track} (\Cref{sec:exp-track-b}), large-scale evolution across the training task pool lifts full-score completion from $52.4\%$ at $h_0$ to \gain{$79.5\%$} (\gain{$+27.1$}\,pp across $h_1$--$h_5$, vs.\ $47.8\%$ for static pass@4; recovering \gain{$65.4\%$} of $0/4$ hard cases) while cutting median assistant turns by \gain{$1.67\times$} ($40 \to 24$, $40.0\%$ lower). Internalized into Qwen3.6-27B and evaluated under each benchmark's native harness without task-specific scaffolds, Task~$\times$~Harness Galaxy surpasses pure task scaling (Static Pass@4) across all three benchmarks---\gain{$+6.30$}\,pp on MCPMark Verified ($79.53$), \gain{$+5.17$}\,pp on AutomationBench ($52.33$), and \gain{$+13.66$}\,pp on SkillsBench ($62.92$), raising the three-benchmark average from $56.55$ to \gain{$64.93$}---while avoiding early baseline saturation and internalizing execution conciseness and verification discipline.

\vspace{4pt}
Our main contributions are as follows:\par\nopagebreak\vspace{-2pt}
\begin{galaxyinsight}[Summary of Contributions]
\begin{enumerate}[leftmargin=1.4em,itemsep=4.5pt,topsep=2pt,label=\textcolor{GalaxyDeep}{\bfseries\arabic*.}]
    \item We design a modular per-task harness evolution loop (\Cref{sec:method-loop}) atop a plug-and-play Fixed Main Loop exposing five selectively activated policy modules (Prompt, Plan, Tool, Memory, Compact), driven by a bounded Generator--Analyst--Evolver CLI loop with in-session Check-as-You-Build validation and five-stage sandbox isolation enforcing a scalar reward boundary.
    \item We scale task-specific evolution across $1{,}000+$ open-source MCP services and $10{,}000+$ tasks in the RSI-Task Galaxy into a combinatorially diverse RSI-Harness Galaxy (\Cref{sec:method-galaxy}), yielding \gain{$7{,}185$} distinct five-module policy combinations across $7{,}245$ classified harnesses (\gain{$99.2\%$} distinct; Top-10 share $0.3\%$, \gain{$99.7\%$} Rank~11+ long tail) and removing the finite hand-authored scaffold ceiling.
    \item We formulate \textbf{harness internalization} (\Cref{sec:method-internalization}, \Cref{sec:exp-track-b}), distilling large-scale Task~$\times$~Harness demonstrations into a single general agent to translate combinatorial harness diversity, task-tailored execution, and hard-case recovery into stronger capability and cross-benchmark generalization, alongside step-matched training dynamics and mechanistic internalization analyses.
    \item We provide comprehensive empirical validation across both test-time and train-time tracks (\Cref{sec:experiments}), demonstrating plug-and-play gains across ReAct and Codex, large-scale hard-case recovery with shorter trajectories, and strong internalized student generalization under native evaluation harnesses.
\end{enumerate}
\end{galaxyinsight}

%% file: sections/related-work.tex
\section{Related Work}
\label{sec:related}

\subsection{Harness Evolution}
\label{sec:related-evo}

Recent studies treat the agent harness---its instructions, planning logic, memory schemas, tool wrappers, and middleware---as an evolvable software artifact rather than a fixed scaffold, building on compound-system optimizers~\citep{khattab2024dspy,yuksekgonul2025textgrad,agrawal2026gepa}, workflow search~\citep{hu2025adas,zhang2025aflow,novikov2025alphaevolve}, and self-modifying agents~\citep{zhang2025dgm,zhang2026hyperagents}. Dedicated harness optimizers differ in evolution unit and feedback source. Benchmark-level methods evolve a shared scaffold or compact population over a target split: \textbf{Meta-Harness}~\citep{lee2026metaharness} grants a proposer filesystem access to prior code, scores, and traces; \textbf{AHE}~\citep{lin2026ahe} uses component, experience, and decision observability; \textbf{RHO}~\citep{pan2026rho} applies retrospective pairwise self-preference over unlabeled trajectories; \textbf{Self-Harness}~\citep{zhang2026selfharness} mines model-specific weaknesses under regression gating; \textbf{HarnessX}~\citep{darwin2026harnessx} refines composable lifecycle processors from execution feedback; \textbf{DarwinX}~\citep{zhang2026darwinx} evolves harness populations via natural selection for cross-benchmark transfer; and \textbf{SearchEvo}~\citep{liu2026searchevo} isolates locked grading via trace-driven single-layer edits. Moving to per-task adaptation, \textbf{JIT-Agent}~\citep{zhang2026jitagent} synthesizes modular harnesses on the fly with mid-execution repair, though inside a bespoke test-time scaffold. RSI-Galaxy instead attaches a decoupled five-module interface atop a plug-and-play Fixed Main Loop under five-stage grader isolation, scaling per-task evolution across $10{,}000+$ MCP tasks to harvest diverse hard-case training data.

\subsection{Environment and Harness Scaling}
\label{sec:related-scaling}

Evidence across coding, desktop, and tool-use benchmarks~\citep{jimenez2024swebench,xie2024osworld,yao2025taubench,patil2025bfcl} shows that agent performance depends jointly on weights and scaffolds---via tailored interfaces~\citep{yang2024sweagent,wang2025openhands}, code actions~\citep{wang2024codeact}, or structured pipelines~\citep{xia2024agentless}. \textbf{Harness-Bench}~\citep{yao2026harnessbench} documents large swings across model--harness pairings, while multi-harness RL studies~\citep{le2026multiharness} show performance varies more across runtime interfaces than across RL algorithms, with narrow scaffolds transferring poorly to unseen harnesses. Alongside earlier execution gyms~\citep{xi2024agentgym,pan2025swegym,jain2025r2egym,yang2025swesmith}, recent environment-scaling and evolution pipelines synthesize verifiable training corpora at scale: \textbf{CompoWorld}~\citep{yang2026compoworld} composes multi-service environments from reusable tools; \textbf{Skill2Env}~\citep{xu2026skill2env} converts skills into capability-oriented environments; \textbf{LegoEnv}~\citep{jiang2026legoenv} evolves modular environment atoms via failure-driven recombination; and \textbf{ZGCM-1.5}~\citep{guan2026zgcm} studies large-scale verifiable post-training across diverse agentic domains. Orthogonally, post-training now scales harness exposure explicitly: \textbf{Kimi~K3}~\citep{kimi2026k3} mixes production harnesses during RL; \textbf{Harness-RL}~\citep{jiang2026harnessrl} stabilizes black-box multi-harness RL via action--argument decoupling; and \textbf{Harness Scaling for Generalizable Agentic RL}~\citep{bai2026harnessscaling} samples orthogonal subsets from a factorized white-box harness space. Rather than scaling tasks under fixed scaffolds or predefined harness grids, RSI-Galaxy couples $10{,}000+$-task MCP scaling with five-module per-task evolution.

\subsection{Train-Time Evolution and Harness Internalization}
\label{sec:related-internalize}

Converting execution feedback into parametric competence builds on self-taught distillation~\citep{zelikman2022star,singh2024restem,schick2023toolformer}, agent fine-tuning~\citep{chen2023fireact,zeng2024agenttuning,chen2024agentflan}, agentic RL~\citep{deepseek2025r1,jin2025searchr1}, and long-horizon agent post-training---such as \textbf{Nanbeige4.3-33B}~\citep{nanbeige2026nanbeige43} for extended coding and coworking workflows and \textbf{AREX-2}~\citep{qian2026arex2} for internalizing iterative reflective loops into model weights. Recent methods coupling harness evolution with parameter updates follow three patterns. First, meta-builder training upgrades the scaffold editor: \textbf{Harness-R1}~\citep{shao2026harnessr1} trains a harness engineer via GRPO to turn failures into patches, and \textbf{JIT-Agent}~\citep{zhang2026jitagent} trains a meta-agent for on-the-fly synthesis. Second, co-evolution alternates scaffold and policy updates: \textbf{AgentEvolver}~\citep{zhai2025agentevolver} pairs self-questioning with experience reuse; \textbf{Self-HPO}~\citep{wei2026selfhpo} alternates failure-driven harness generation with RL; and \textbf{CoEvo-RSI}~\citep{su2026coevorsi} coordinates domain harness archives with iterative SFT and merging. Third, closest to our internalization stage (\Cref{sec:method-internalization}), \textbf{Harness-Zero}~\citep{ye2026harnesszero} distills agent-as-harness policies with action-space alignment so custom wrappers can be stripped at inference. RSI-Galaxy extends this line by unifying per-task evolution, $10{,}000+$-task MCP scaling, and internalization to harvest hard-case traces inaccessible to static retries into one general agent without custom scaffolds.

%% file: sections/method.tex
\section{Method: The RSI-Galaxy Framework}
\label{sec:method}

RSI-Galaxy operationalizes the \textbf{Evolve--Scale--Internalize} pipeline for general agents across three sequential stages. First, the Auto-Harness Loop \textbf{evolves} task-specific policy modules around a fixed execution loop (\Cref{sec:method-loop}). Second, we \textbf{scale} this loop across $10{,}000+$ tasks in the Task Galaxy to grow a combinatorially diverse archive of harnesses and execution traces (\Cref{sec:method-galaxy}). Third, we \textbf{internalize} successful traces from this archive into the weights of a single shared execution model (\Cref{sec:method-internalization}).

\subsection{Task-Specific Auto-Harness Loop}
\label{sec:method-loop}

\subsubsection{Plug-and-Play Modular Harness}
\label{sec:method-modular}

Let $\mathcal{D}_{\mathrm{task}}$ denote a heterogeneous task corpus. Each task $t = (q_t, \mathcal{T}_t, \mathcal{E}_t) \in \mathcal{D}_{\mathrm{task}}$ specifies a public natural-language instruction $q_t$, a set of callable base tool interfaces $\mathcal{T}_t$, and an interactive environment $\mathcal{E}_t$ paired with a private grading function $R_t(\mathrm{state}) \in [0, 1]$ defined over terminal environment state and workspace deliverables. Given a fixed execution backbone $p_\theta$, an agent harness $h_t$ governs instruction framing, subgoal planning, auxiliary tool composition, working-state persistence, and context compaction throughout interaction with $\mathcal{E}_t$.

Directly evolving an entire agent runtime from scratch conflates low-level execution plumbing---turn loops, tool dispatch, permission enforcement, compaction triggers, and trace serialization---with high-level task strategy. Mutating runtime control flow routinely introduces brittle infrastructure bugs that consume evolution budget on plumbing repairs, corrupts uniform trajectory export, and locks discovered improvements to a bespoke codebase that cannot port across production frameworks. RSI-Galaxy instead pins all invariant runtime mechanics inside a shared \textbf{Fixed Main Loop} $\mathcal{M}$---designed to bind via lightweight adapters to mainstream runtimes including \texttt{Codex}, \texttt{Claude Code}, \texttt{DeepSeek Harness}, \texttt{Pi}, and \texttt{ReAct}~\citep{yao2023react} (with our benchmark and Galaxy rollouts executed atop ReAct and Codex)---and restricts evolutionary edits exclusively to a five-module policy interface indexed by $\mathcal{P} = \{\mathrm{prompt}, \mathrm{plan}, \mathrm{tool}, \mathrm{memory}, \mathrm{compact}\}$:
\begin{equation}
h_{t,i} = \Bigl(\mathcal{M};\; \pi_{t,i}^{\mathrm{prompt}},\; \pi_{t,i}^{\mathrm{plan}},\; \pi_{t,i}^{\mathrm{tool}},\; \pi_{t,i}^{\mathrm{memory}},\; \pi_{t,i}^{\mathrm{compact}}\Bigr), \qquad i \in \{0, 1, \dots, K\},
\label{eq:harness-factorization}
\end{equation}
where $i$ indexes formal candidate submissions along the evolution chain of task $t$ under a bounded revision ceiling $K$; \Cref{sec:method-gae} formalizes how candidates are generated, executed, scored, and revised.

\begin{figure}[!t]
\centering\includegraphics[width=0.95\linewidth]{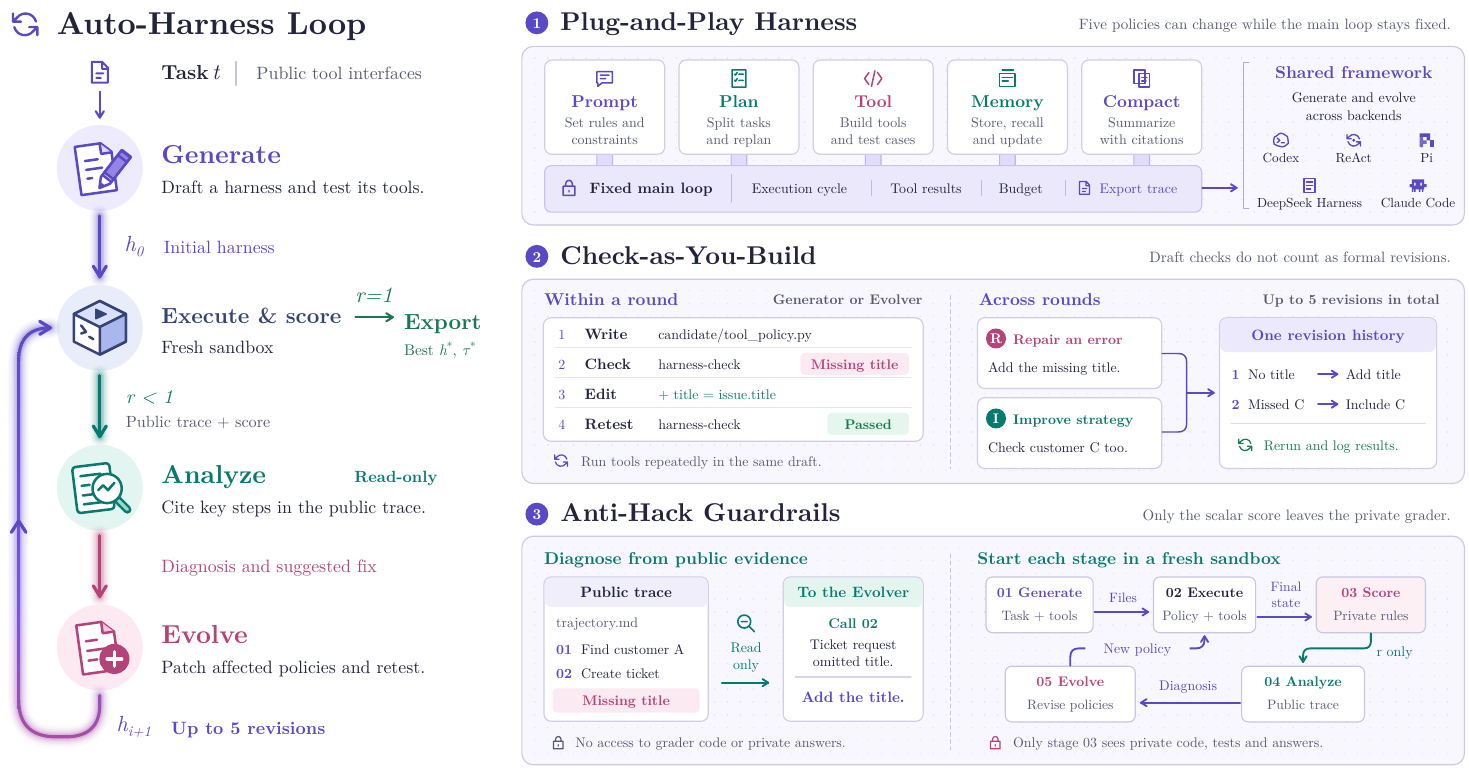}
\caption{\textbf{Task-specific Auto-Harness Loop.} The Generator drafts a five-module harness over a fixed main loop (1) with pre-submission checks (2); sandbox rollouts emit only a scalar reward (3), and the Analyzer--Evolver loop patches affected modules for up to $K$ revisions.}
\label{fig:auto-harness-loop}
\end{figure}

Empirical failure modes in long-horizon tool use separate naturally along these five orthogonal policy modules, enabling localized attribution and surgical revision without perturbing unrelated behavior (\Cref{fig:auto-harness-loop}, panel~1):
\begin{enumerate}[leftmargin=1.5em,itemsep=2pt,topsep=2pt]
    \item \textbf{\texttt{Prompt} ($\pi_{t,i}^{\mathrm{prompt}} \in \Pi^{\mathrm{prompt}}$):} Always active; specifies task-level decision criteria, source-of-truth precedence, mutation guardrails, stopping conditions, and required deliverable formatting.
    \item \textbf{\texttt{Plan} ($\pi_{t,i}^{\mathrm{plan}} \in \Pi^{\mathrm{plan}} \cup \{\varnothing\}$):} Selectively activated; encodes subgoal decomposition, dependency ordering, evidence-triggered replanning rules, and pre-handoff completion gates.
    \item \textbf{\texttt{Tool} ($\pi_{t,i}^{\mathrm{tool}} \in \Pi^{\mathrm{tool}} \cup \{\varnothing\}$):} Selectively activated; synthesizes executable auxiliary helper tools---composing base MCP calls, local data transforms, or batch validation logic paired with live \texttt{test\_cases}, echoing code-based skill synthesis~\citep{wang2024voyager}---whenever raw tool interfaces are overly granular or error-prone.
    \item \textbf{\texttt{Memory} ($\pi_{t,i}^{\mathrm{memory}} \in \Pi^{\mathrm{memory}} \cup \{\varnothing\}$):} Selectively activated; governs working-state persistence (entity identifiers, pagination cursors, confirmed side effects) and cross-turn recall protocols.
    \item \textbf{\texttt{Compact} ($\pi_{t,i}^{\mathrm{compact}} \in \Pi^{\mathrm{compact}}$):} Governs context-summary schemas, required fact sections, and verbatim retention rules under runtime context caps.
\end{enumerate}
Crucially, selective activation ($\varnothing$ denoting module omission/default passthrough for \texttt{Plan}, \texttt{Tool}, and \texttt{Memory}) allows straightforward tasks to execute without extraneous planning or helper overhead while retaining full five-module coordination on complex multi-turn workflows.

\subsubsection{Generate, Analyze, and Evolve}
\label{sec:method-gae}

Initializing every task from a shared static baseline anchors evolution to a single inductive bias and narrows policy diversity across tasks. In the Galaxy collection, RSI-Galaxy initiates each task from scratch via a dedicated \textbf{generator} $G$, which observes only the public task instruction $q_t$ and base tool schemas $\mathcal{T}_t$ and drafts an initial, selectively activated harness tailored to the task horizon, tool surface, and operational constraints:
\begin{equation}
h_{t,0} = G\bigl(q_t,\, \mathcal{T}_t\bigr).
\label{eq:generate}
\end{equation}
For test-time evaluation on public benchmarks, we skip the initial generation step and initialize $h_{t,0}$ directly as the unmodified target base harness (e.g., ReAct or Codex), isolating pure trace-driven evolution under faithful native benchmark protocols (\Cref{sec:exp-track-a}). During post-execution refinement, forensic trace analysis and multi-module patching impose competing cognitive demands: merging both into a single prompt degrades attribution precision and induces overly broad rewrites. Post-execution refinement is therefore partitioned between a read-only \textbf{analyst} $A$, tasked with call-indexed root-cause diagnosis, and an \textbf{evolver} $V$, tasked with applying minimal, module-scoped patches. All three roles operate as tool-using CLI agents within scoped workspaces, inspecting files, querying logs, running preflight checks, and editing policy artifacts directly (\Cref{fig:auto-harness-loop}).

Each submitted candidate $h_{t,i}$ is first validated and content-hashed ($\mathrm{sha256}(h_{t,i})$) by host admission, yielding $\mathrm{ok}_{t,i} \in \{0, 1\}$. An admitted candidate is frozen and executed by the Fixed Main Loop inside a freshly reset sandbox, after which the private grader scores the terminal state:
\begin{equation}
\bigl(\tau_{t,i},\, \mathrm{state}_{t,i}\bigr) \sim \mathcal{M}\bigl(p_\theta,\, h_{t,i}\bigr) \leftrightarrow \mathcal{E}_t, \qquad r_{t,i} = R_t\bigl(\mathrm{state}_{t,i}\bigr) \in [0, 1],
\label{eq:rollout}
\end{equation}
where $\tau_{t,i}$ denotes the public execution trace (\texttt{trajectory.md}, call-indexed tool receipts, and workspace deliverables), $r_{t,i}$ is the scalar outcome reward, and $\mathrm{clean}_{t,i} \in \{0, 1\}$ flags clean termination (no runtime crash, timeout, or turn-limit exhaustion). A candidate \textbf{solves} task $t$ if and only if it attains full score, $r_{t,i} = 1$. Any run that does not achieve an admitted, clean full score ($r_{t,i} < 1$ or $\mathrm{clean}_{t,i} = 0$) triggers failure-driven refinement, in which the analyst and evolver produce the next candidate:
\begin{equation}
\mathrm{diag}_i = A\bigl(h_{t,i},\, \tau_{t,i},\, r_{t,i}\bigr), \qquad h_{t,i+1} = V\bigl(h_{t,i},\, \mathrm{diag}_i,\, \mathrm{hist}_{t,i}\bigr),
\label{eq:analyze-evolve}
\end{equation}
where $\mathrm{diag}_i$ is a call-cited, module-level diagnosis and $\mathrm{hist}_{t,i} = \{(\mathrm{diag}_j,\, \Delta h_{t,j},\, r_{t,j})\}_{j<i}$ is the revision ledger of prior diagnoses, module diffs $\Delta h_{t,j}$ (from $h_{t,j}$ to $h_{t,j+1}$), and scores, which prevents cyclic regressions. \Cref{eq:analyze-evolve} makes the information boundary explicit: $A$ conditions only on the public trace and the scalar reward, never on $R_t$, hidden tests, or reference answers (\Cref{sec:method-guardrails}), and $V$ edits only the five policy modules of \Cref{eq:harness-factorization} while $\mathcal{M}$ stays fixed. If admission fails ($\mathrm{ok}_{t,i} = 0$), no rollout is executed; the host's admission error replaces $\mathrm{diag}_i$ as input to $V$, and the repair draws on the same revision budget.

The chain $h_{t,0} \to h_{t,1} \to \cdots$ runs up to a bounded ceiling of $K$ formal revisions. Once a candidate first achieves an admitted, clean full score ($r_{t,i} = 1, \mathrm{clean}_{t,i} = 1$) with revision budget remaining ($i < K$), the loop supports an optional one-more-loop refinement pass: the analyst $A$ and evolver $V$ inspect the passing trace $\tau_{t,i}$ to prune redundant steps, streamline tool usage, or harden edge-case reliability, evaluating one additional candidate $h_{t,i+1}$ in a fresh sandbox. The refined candidate supersedes the earlier passing harness only if it preserves a clean full score ($r_{t,i+1} = 1, \mathrm{clean}_{t,i+1} = 1$); otherwise, selection retains the prior passing harness. In our benchmark and large-scale Galaxy experiments (\Cref{sec:experiments}), we omit this optional post-pass round and stop upon the first clean full score to conserve rollout compute. Over the admitted index set $\mathcal{C}_t = \{\, i \in \{0, \dots, K\} \mid \mathrm{ok}_{t,i} = 1 \,\}$, the host deterministically selects the best harness and its trajectory by lexicographic ranking on score, clean termination, and revision index:
\begin{equation}
i_t^* = \arg\max_{i \in \mathcal{C}_t} \bigl(r_{t,i},\, \mathrm{clean}_{t,i},\, i\bigr), \qquad h_t^* = h_{t,i_t^*}, \qquad \tau_t^* = \tau_{t,i_t^*}.
\label{eq:selection}
\end{equation}
Task $t$ counts as solved if and only if $r_{t,i_t^*} = 1$, in which case $\tau_t^*$ is a passing demonstration eligible for export (\Cref{sec:method-internalization}). In \Cref{sec:experiments}, we drop the task index $t$ and write $h_0$ for the generated initial harness (\Cref{eq:generate}), $h^*$ for the selected evolved harness, and $\tau^*$ for the passing execution trajectory generated by $h^*$ (\Cref{eq:selection}).

Because full multi-turn environment rollouts dominate evolution latency, spending formal cross-round revisions on schema violations, ungrounded prompt citations, or parameter bugs in synthesized helpers wastes compute. Both the generator and evolver therefore perform in-session \textbf{Check-as-You-Build} validation using three host-provided preflight utilities: \texttt{harness-lint} (checking schema validity and source-quote grounding), \texttt{harness-check} (executing all synthesized helper \texttt{test\_cases} inside a constrained sandbox), and \texttt{harness-submit}. Defects caught in-session are patched and re-checked immediately without incrementing the formal revision index $i$, reserving formal cross-round iterations strictly for execution-strategy refinement (\Cref{fig:auto-harness-loop}, panel~2).

\subsubsection{Anti-Hack Guardrails}
\label{sec:method-guardrails}

Iterative per-task evolution introduces an acute reward-hacking hazard: if generation or diagnostic agents can read private grading scripts, hidden assertions, or gold reference answers, evolution can collapse onto answer-specific shortcuts rather than transferable execution policies, compromising both evaluation and downstream training corpora. RSI-Galaxy enforces evaluation hygiene through two structural guardrails (\Cref{fig:auto-harness-loop}, panel~3):
\begin{itemize}[leftmargin=1.4em,itemsep=2.5pt,topsep=2pt]
    \item \textbf{Per-Stage Sandbox Isolation.} Every stage---\texttt{Generate} (Stage~01), \texttt{Execute} (Stage~02), \texttt{Score} (Stage~03), \texttt{Analyze} (Stage~04), and \texttt{Evolve} (Stage~05)---as well as every rollout executes inside a freshly provisioned isolated sandbox, forwarding only the minimal artifact required by the next stage. Private grading code, reference solutions, and hidden test suites are mounted exclusively inside the Stage~03 Scoring Sandbox and remain physically unreachable from the filesystem and network environments of all upstream and downstream stages.
    \item \textbf{Scalar Outcome Feedback Boundary.} Evolutionary feedback follows an RL-style scalar reward interface: across the Stage~03 scoring vault boundary, the standard pipeline emits \textbf{only} a scalar outcome reward $r_{t,i}$, while public execution traces $\tau_{t,i}$ (\texttt{trajectory.md}, call-indexed tool receipts, and workspace deliverables) originate exclusively from Stage~02. The read-only Analyst must infer root causes strictly from these public artifacts and cite explicit call indices. Although same-task scalar scoring still supplies an outcome adaptation signal during evolution, sealing grading internals inside Stage~03 maintains a uniform private-grader boundary across all tasks.
\end{itemize}

\subsection{From Task-Galaxy to Harness-Galaxy}
\label{sec:method-galaxy}

\subsubsection{RSI-Task Galaxy: Large-Scale Diverse Task Construction}
\label{sec:method-task-galaxy}

Scaling per-task evolution over a narrow, homogeneous benchmark yields repetitive policy variants rather than genuine behavioral breadth. Building beyond earlier large-scale REST API datasets~\citep{qin2024toolbench} and active MCP tool-routing studies~\citep{fei2025mcpzero,mo2025livemcpbench}, we aggregate \textbf{1,000+ open-source Model Context Protocol (MCP) services} across $12$ named service domains from public MCP registries (Smithery, \texttt{mcp.so}, and the official MCP Registry) together with open-source MCP corpora and benchmarks including MCP-Flow~\citep{wang2026mcpflow}, ToolGym/C-World~\citep{xi2026cworld}, TOUCAN~\citep{xu2025toucan}, MCPMark~\citep{wu2025mcpmark}, and MCP-Universe~\citep{luo2025mcpuniverse}. Every service passes automated dependency installation, sandbox handshake validation, and live tool-surface probing before admission into the production pool.

\begin{figure}[!t]
\centering
\includegraphics[width=\linewidth]{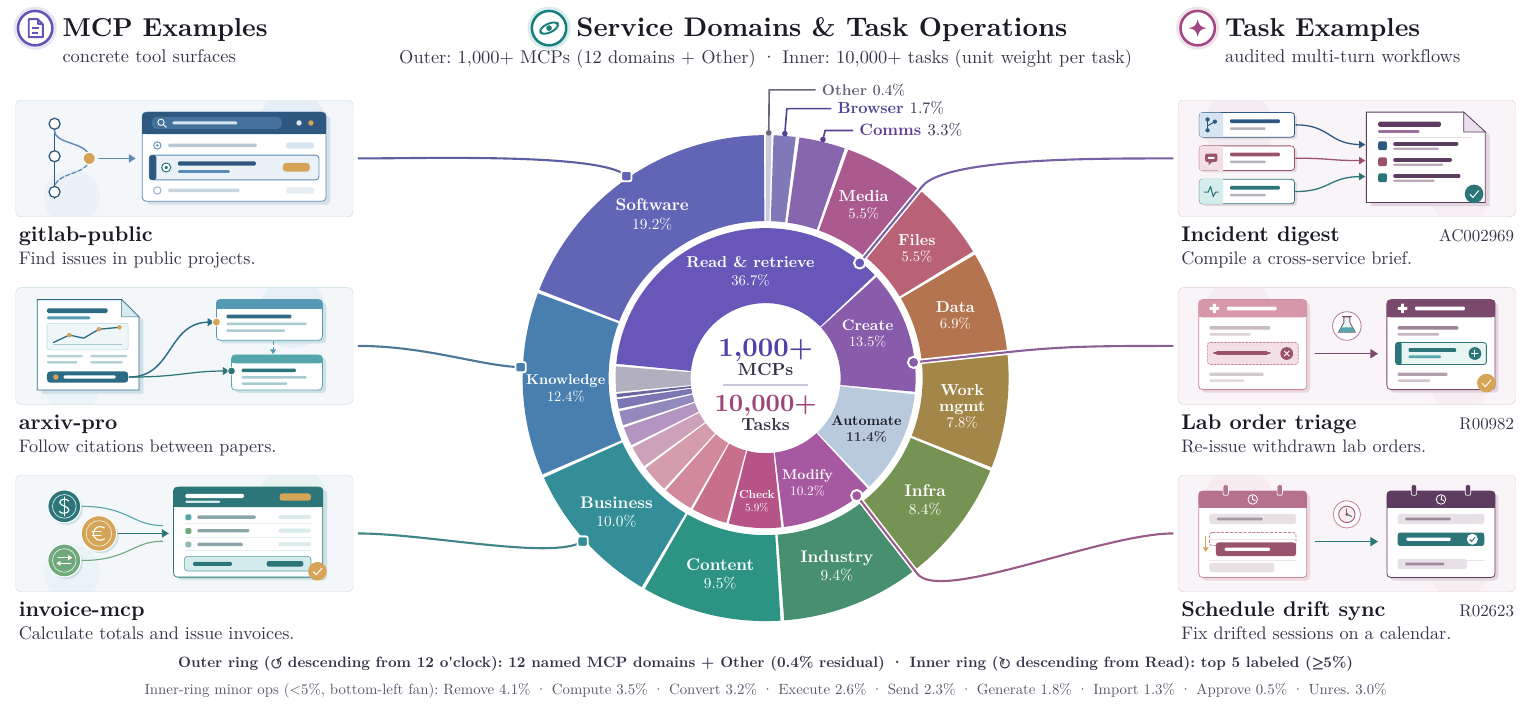}
\caption{\textbf{Breadth of the RSI-Task Galaxy.} Outer ring: $1{,}000+$ MCP services across $12$ named domains plus Other ($0.4\%$); inner ring: task operation distribution across $10{,}000+$ MCP tasks (including workflow-automation operations, unit weight per task).}
\label{fig:task-galaxy}
\end{figure}

Over this audited MCP pool, we synthesize the \textbf{RSI-Task Galaxy} ($10{,}000+$ tasks) via a three-stage automated pipeline. First, for stateful MCP servers, we initialize and freeze resettable world states inside isolated sandboxes so that every rollout starts from an identical reproducible snapshot. Second, an authoring agent interacts directly with live MCP servers to synthesize single-MCP and cross-service multi-MCP tasks, jointly producing the natural-language task specification, initial workspace, executable reference solution, and programmatic grader. Third, every candidate task undergoes automated quality gating: deterministic replay checks (requiring failure on the initial state and full pass under the reference solution), MCP-necessity ablation (confirming the task cannot be solved when the target MCP server is disabled), and multi-tier model cascade probing to prune trivial or unsolvable instances. \Cref{fig:task-galaxy} illustrates the breadth of the resulting task pool across MCP service domains and task operations.

\subsubsection{RSI-Harness Galaxy and Combinatorial Diversity}
\label{sec:method-harness-galaxy}

Given the $10{,}000+$ tasks in RSI-Task Galaxy, we construct the \textbf{RSI-Harness Galaxy} by executing the per-task Auto-Harness Loop (\Cref{sec:method-loop}, \Cref{fig:auto-harness-loop}) independently and in parallel across tasks inside isolated sandboxes. Each task starts from a dedicated genesis synthesis $h_{t,0}$ checked in-session via Check-as-You-Build; tasks not achieving full score proceed to bounded trace-driven evolution (Analyze $\to$ Evolve $\to$ fresh sandbox re-evaluation, up to $K$ formal revisions). For each completed chain $t \in \mathcal{D}_{\mathrm{completed}}$ with a non-empty admitted set $\mathcal{C}_t$, the selected pair $(h_t^*, \tau_t^*)$ from \Cref{eq:selection} forms the task-indexed archive and its passing demonstration subset $\mathcal{D}_{\mathrm{pass}} = \{t \in \mathcal{D}_{\mathrm{completed}} \mid r_{t,i_t^*} = 1\}$:
\begin{equation}
\mathcal{H}_{\mathrm{galaxy}} = \bigl\{\, (t,\, h_t^*,\, \tau_t^*) \;\big|\; t \in \mathcal{D}_{\mathrm{completed}},\; \mathcal{C}_t \neq \emptyset \,\bigr\}, \qquad \mathcal{H}_{\mathrm{pass}} = \bigl\{\, (t,\, h_t^*,\, \tau_t^*) \in \mathcal{H}_{\mathrm{galaxy}} \;\big|\; t \in \mathcal{D}_{\mathrm{pass}} \,\bigr\}.
\label{eq:galaxy-archive}
\end{equation}

\begin{figure}[!t]
\centering
\includegraphics[width=\linewidth]{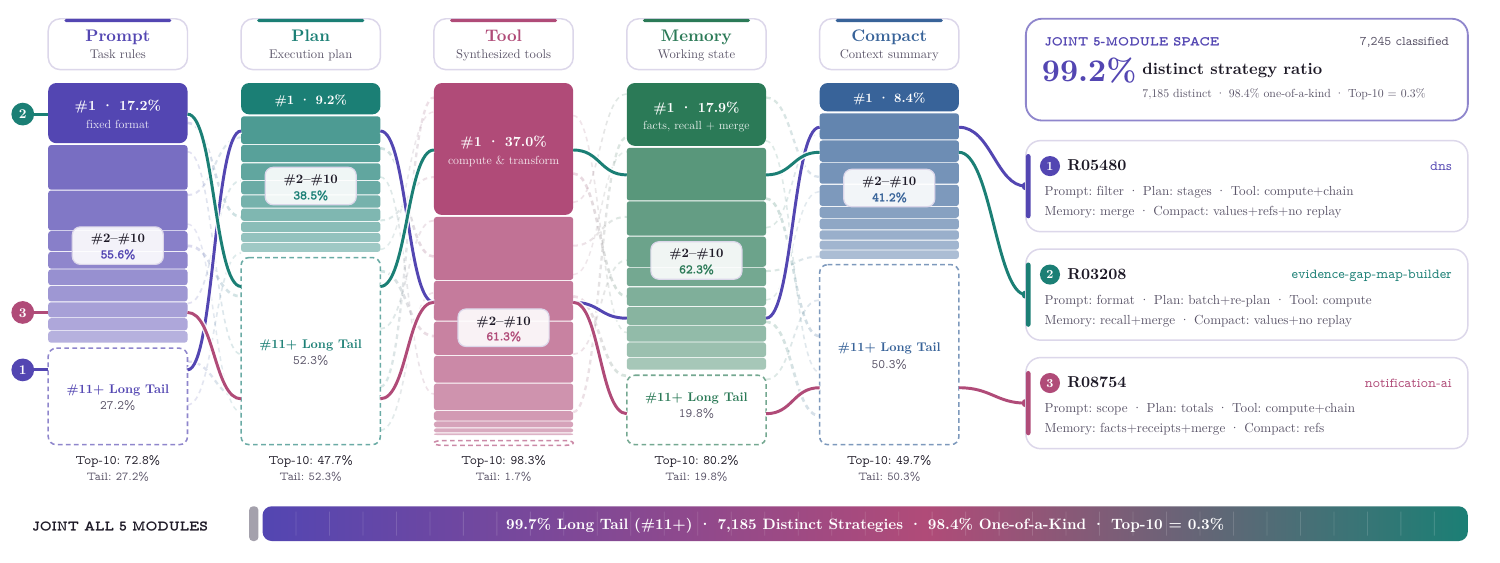}
\caption{\textbf{Combinatorial diversity of the RSI-Harness Galaxy.} Individual modules concentrate on reusable top-10 strategies ($47.7\%$--$98.3\%$), whereas joint five-module recipes yield $7{,}185$ distinct combinations across $7{,}245$ classified harnesses ($99.2\%$ distinct; $99.7\%$ Rank~11+ long tail). Colored paths trace three examples (module shares rounded to $0.1\%$).}
\label{fig:diversity}
\end{figure}

To examine whether large-scale per-task synthesis collapses onto repetitive templates, we semantically classify the concrete strategies adopted within each module and compare how often tasks share individual module strategies versus the same joint five-module combination. As shown in \Cref{fig:diversity}, individual modules concentrate around interpretable building blocks---with the ten most common strategies covering $98.3\%$ of tasks in \texttt{Tool}, $72.8\%$--$80.2\%$ in \texttt{Prompt} and \texttt{Memory}, and $47.7\%$--$49.7\%$ in \texttt{Plan} and \texttt{Compact}. Across all five modules jointly, however, the labeled distribution expands combinatorially: \gain{$7{,}185$ distinct five-module policy combinations} emerge across $7{,}245$ classified harnesses (\gain{$99.2\%$} distinct; $98.4\%$ one-of-a-kind), with the Top-10 combinations covering just $0.3\%$ and Rank~11+ accounting for \gain{$99.7\%$}. These statistics document low template repetition under our five-module labeling scheme, indicating that finite hand-authored scaffold grids span only a tiny sliver of the task-induced combinatorial policy space.

Across the RSI-Harness Galaxy, each module instantiates a broad family of concrete strategies tailored to task structure: \texttt{Prompt} encodes filtering rules, domain scoping, mutation guardrails, and fixed deliverable formats; \texttt{Plan} specifies staged execution, batched subgoals, verification totals, and error-triggered replanning; \texttt{Tool} synthesizes computation, data transformation, and chained multi-call helpers; \texttt{Memory} manages structured fact persistence, action receipts, cross-turn recall, and state merging; and \texttt{Compact} defines key-value retention, reference preservation, and no-replay summary schemas. Concrete multi-round evolution walkthroughs illustrating how these five modules combine across diverse tasks appear in \Cref{sec:exp-train-casestudy} and Appendix~\ref{app:evo-cases}.

\subsection{Harness Internalization}
\label{sec:method-internalization}

Our goal is to transfer the execution capabilities discovered across many task-specific harnesses into the weights of a single general agent. We call this stage \textbf{harness internalization}. By scaling independent per-task evolution across the Task~$\times$~Harness Galaxy, each solved task contributes a passing execution trace $\tau_t^*$ produced by its tailored harness $h_t^*$---unifying broad behavioral diversity, better task-aligned execution, higher execution efficiency, and hard-case coverage unreachable by static retries. We train the student model $p_\phi$ directly on these collected trajectories via supervised fine-tuning (SFT), distilling harness-guided planning, tool use, verification, and conciseness into model parameters to strengthen overall capability and cross-benchmark generalization.

\Cref{sec:exp-track-b} tests whether these strategies transfer when every student uses each benchmark's native harness on held-out tasks, contrasting pure task scaling against task-by-harness scaling across both step-matched checkpoints and budget-aligned main evaluation checkpoints.

%% file: sections/experiments.tex
\section{Experiments}
\label{sec:experiments}

Our experiments proceed in two stages that follow the \textbf{Evolve--Scale--Internalize} paradigm. We first validate the Auto-Harness Loop at test time on public benchmarks (\Cref{sec:exp-track-a}). Holding the executor fixed, we examine whether plug-and-play task-specific harness evolution improves performance across distinct production base harnesses and where the gains originate; this establishes that the loop itself is effective. We then turn to train time (\Cref{sec:exp-track-b}), where we scale the loop across thousands of heterogeneous environments and internalize the resulting execution traces into the weights of a single general agent.

\subsection{Test-time Harness Evolution on Benchmarks}
\label{sec:exp-track-a}

\subsubsection{Settings}
\label{sec:exp-test-settings}

\paragraph{Models, benchmarks, and unified metrics.}
We use DeepSeek-V4.1-Flash-1017 (reasoning effort set to max) both to drive the Auto-Harness Loop (analysis and evolution) and to execute every candidate harness. Because the executor model is held fixed across all compared arms, performance differences isolate the effect of the harness alone. We evaluate across the complete task suites of three public general-agent benchmarks spanning distinct tool-use regimes: AutomationBench~\citep{shepard2026automationbench} (v1.0.6, \texttt{public-600} split, 600 tasks across six domains), MCPMark Verified~\citep{wu2025mcpmark} (127 tasks), and SkillsBench~\citep{li2026skillsbench} (v1.1, 87 tasks), totaling 814 tasks. To align test-time evaluation directly with each benchmark's official protocol and with our train-time evaluation in \Cref{sec:exp-track-b}, we report strict full-pass rate ($r = 1$) on AutomationBench and MCPMark Verified, and official full-set mean reward on SkillsBench (all 87 tasks with skills enabled). Because all arms in this section run under unified ReAct/Codex scaffolds with high reasoning budgets, raw baseline figures are not directly comparable to the default-scaffold external leaderboard entries cited for reference in \Cref{tab:track-b}.

\paragraph{Plug-and-play base harnesses and evolution protocol.}
A core design principle of RSI-Galaxy is that its five-module evolutionary interface plugs into existing execution loops without modifying runtime plumbing (\Cref{sec:method-modular}). To test this portability directly while staying as faithful as possible to each benchmark's native evaluation protocol, we make two choices. First, rather than evaluating on a single scaffold, we run the full three-benchmark suite independently on \textbf{two distinct production base harnesses}: a lightweight \textbf{ReAct} loop and the \textbf{Codex} agent harness. Second, we \textbf{skip the initial Generate stage} and initialize $h_0$ directly as the unmodified base harness itself ($h_0 = \mathrm{Base}$); prompt refinements, subgoal plans, auxiliary tools, memory protocols, and compaction policies enter solely through trace-driven Analyze--Evolve revisions ($h_1$--$h_5$, budget $K = 5$) triggered whenever $h_0$ does not cleanly solve the task. Tools, skill conditions, per-run limits, and private graders are identical across arms. Each chain stops upon its first clean full-score run ($r = 1$) or after $K = 5$ revisions, and the selected harness $h^*$ is then frozen and re-executed once ($k = 1$) inside a fresh sandbox across the entire benchmark---comparing strictly against the same arm's clean $h_0$ ($k = 1$) baseline rather than evolution-time scores.

\subsubsection{Harness Evolution Results}
\label{sec:exp-test-main}

\begin{figure}[!t]
\centering
\includegraphics[width=\linewidth]{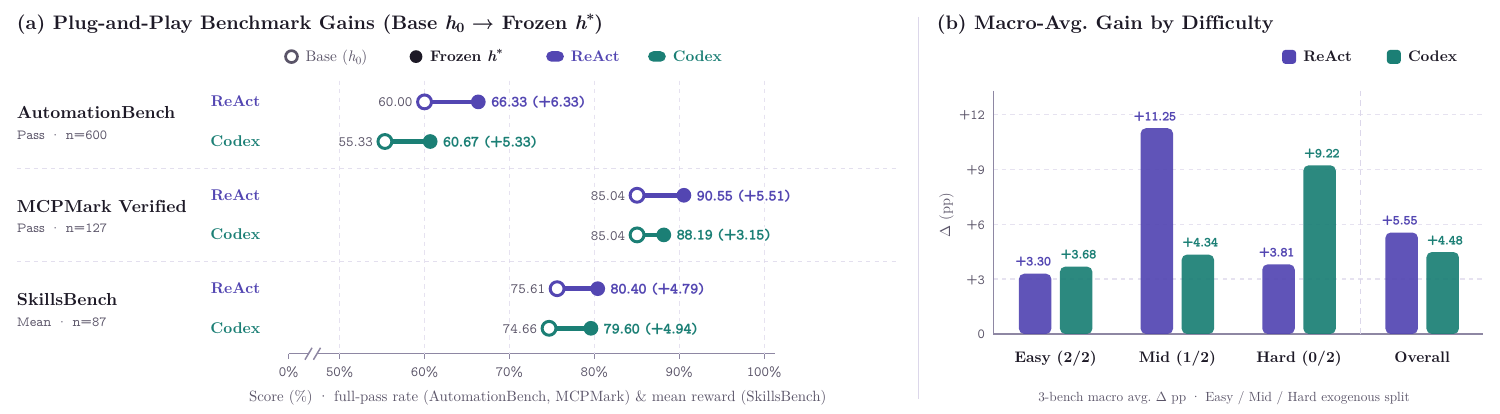}
\caption{\textbf{Plug-and-play test-time harness evolution on DeepSeek-V4.1-Flash-1017 across ReAct and Codex.} \textbf{(a)}~Overall benchmark scores comparing unmodified base harnesses ($h_0$, $k = 1$) against frozen evolved harnesses ($h^*$, re-executed in fresh sandboxes, $k = 1$) across AutomationBench (Pass, $n = 600$), MCPMark Verified (Pass, $n = 127$), and SkillsBench (Mean, $n = 87$). \textbf{(b)}~Three-benchmark macro-average gain ($\Delta$, pp) stratified by exogenous difficulty---Easy (2/2): $n = 224/90/44$, Mid (1/2): $n = 133/25/20$, Hard (0/2): $n = 243/12/23$---computed from unrounded values over full-suite denominators.}
\label{fig:testtime-main}
\end{figure}

\Cref{fig:testtime-main}a confirms that plug-and-play harness evolution improves \textbf{all six} base-harness and benchmark combinations with the executor model held fixed. Starting directly from the unmodified \textbf{ReAct} base harness, frozen evolved harnesses $h^*$ raise AutomationBench pass rate by \gain{+6.33}\,pp ($60.00 \rightarrow 66.33$), MCPMark Verified pass rate by \gain{+5.51}\,pp ($85.04 \rightarrow 90.55$), and SkillsBench full-set mean reward by \gain{+4.79}\,pp ($75.61 \rightarrow 80.40$), lifting the three-benchmark macro average from $73.55\%$ to $79.10\%$ (\gain{+5.55}\,pp). Plugging the exact same evolutionary loop onto the \textbf{Codex} harness reproduces consistent gains across every benchmark: \gain{+5.33}\,pp on AutomationBench ($55.33 \rightarrow 60.67$), \gain{+3.15}\,pp on MCPMark Verified ($85.04 \rightarrow 88.19$), and \gain{+4.94}\,pp on SkillsBench ($74.66 \rightarrow 79.60$), raising the three-benchmark macro average from $71.68\%$ to $76.15\%$ (\gain{+4.48}\,pp). Because initial generation is skipped ($h_0 = \mathrm{Base}$) and both runtimes use distinct tool-dispatch conventions, these gains verify that our five-module evolutionary interface operates as a genuine plug-and-play layer atop heterogeneous production harnesses.

\begin{figure}[!t]
\centering
\includegraphics[width=\linewidth]{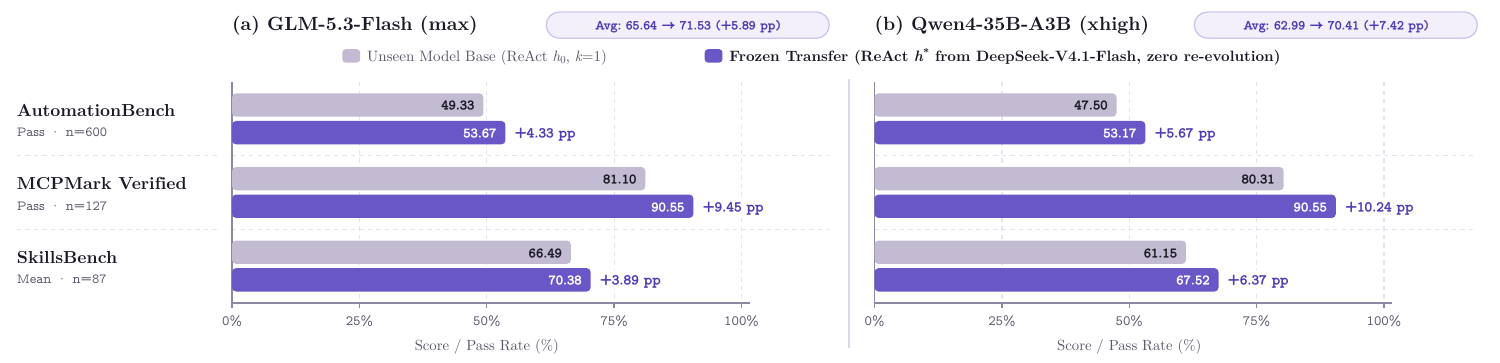}
\caption{\textbf{Zero-re-evolution cross-model generalization of frozen ReAct harnesses.} Harnesses $h^*$ evolved solely on DeepSeek-V4.1-Flash-1017 ($h_0 = \mathrm{Base}$) are frozen and executed once ($k = 1$, zero edits) on two unseen backbones---\textbf{(a)}~GLM-5.3-Flash (max) and \textbf{(b)}~Qwen4-35B-A3B (xhigh)---against each model's unmodified ReAct base ($h_0$). Metrics match \Cref{fig:testtime-main} (pass rate on AutomationBench/MCPMark; mean reward on SkillsBench).}
\label{fig:testtime-transfer}
\end{figure}

\paragraph{Where does evolution help?}
We define task difficulty \textbf{exogenously} using two independent reference models---GLM-5.3-Flash (max) and Qwen4-35B-A3B (xhigh)---evaluated under our unified ReAct high-reasoning setup (achieving base pass rates of $49.33\%/47.50\%$ on AutomationBench, $81.10\%/80.31\%$ on MCPMark Verified, and $64.37\%/59.77\%$ binary pass rates on SkillsBench---used to define the $2/2$--$0/2$ difficulty split, corresponding to $66.49\%/61.15\%$ official mean rewards in \Cref{fig:testtime-transfer}---distinct from the default-scaffold external leaderboard entries cited in \Cref{tab:track-b}): a task is \textbf{Easy} if both solve it (2/2), \textbf{Mid} if exactly one solves it (1/2), and \textbf{Hard} if neither solves it (0/2). \Cref{fig:testtime-main}b aggregates the three-benchmark macro-average gain across these difficulty tiers: every one of the $18$ disjoint (Harness $\times$ Benchmark $\times$ Difficulty) strata achieves a non-negative change ($\ge 0.00$\,pp), with the largest gains consistently emerging beyond the ceiling-saturated Easy tier (where base scores already sit at $87.95\%$--$93.33\%$, macro-averaging $+3.30$\,pp on ReAct and $+3.68$\,pp on Codex). On \textbf{ReAct}, gains peak sharply in the Mid tier (\gain{+11.25}\,pp macro-average, unlocking near-ceiling reliability on MCPMark Mid at \gain{+20.00}\,pp, $76.00 \rightarrow 96.00$, and SkillsBench Mid at \gain{+10.00}\,pp, $75.00 \rightarrow 85.00$) alongside a major Hard-tier breakthrough on AutomationBench (\gain{+10.70}\,pp, $+42.6\%$ relative; $25.10 \rightarrow 35.80$; Hard macro-average $+3.81$\,pp). On \textbf{Codex}, gains grow monotonically with difficulty---from $+3.68$\,pp on Easy to $+4.34$\,pp on Mid (including \gain{+9.02}\,pp on AutomationBench Mid) and \gain{+9.22}\,pp on Hard, driven by strong Hard-tier lifts across AutomationBench (\gain{+5.35}\,pp, $+25.5\%$ relative), MCPMark (\gain{+16.67}\,pp, $41.67 \rightarrow 58.33$), and SkillsBench (\gain{+5.65}\,pp, $38.91 \rightarrow 44.57$). Note that MCPMark Hard ($n = 12$) and SkillsBench Mid/Hard ($n = 20$--$23$) have small denominators, so per-stratum percentages should be read alongside the task counts $n$ reported in \Cref{fig:testtime-main}.

\paragraph{Cross-model generalization without re-evolution.}
To test whether evolved harnesses encode transferable task policies rather than overfitting to the source executor, we freeze the exact ReAct harnesses $h^*$ evolved on DeepSeek-V4.1-Flash-1017 ($h_0 = \mathrm{Base}$) and execute them once ($k = 1$) in fresh sandboxes with zero additional evolution across two unseen models from distinct families: \textbf{GLM-5.3-Flash (max)} and \textbf{Qwen4-35B-A3B (xhigh)} (\Cref{fig:testtime-transfer}). Frozen transfer improves all six model--benchmark pairs. On \textbf{GLM-5.3-Flash}, pass rate rises by \gain{+4.33}\,pp on AutomationBench ($49.33\% \to 53.67\%$, $+76/-50$) and \gain{+9.45}\,pp on MCPMark Verified ($81.10\% \to 90.55\%$, $+16/-4$), while SkillsBench mean reward climbs by \gain{+3.89}\,pp ($66.49\% \to 70.38\%$; pass $64.37\% \to 67.82\%$), lifting the three-benchmark average from $65.64\%$ to $71.53\%$ (\gain{+5.89}\,pp). On \textbf{Qwen4-35B-A3B}, pass rate rises by \gain{+5.67}\,pp on AutomationBench ($47.50\% \to 53.17\%$, $+71/-37$) and \gain{+10.24}\,pp on MCPMark Verified ($80.31\% \to 90.55\%$, $+15/-2$), while SkillsBench mean reward grows by \gain{+6.37}\,pp ($61.15\% \to 67.52\%$; pass $59.77\% \to 63.22\%$), lifting the three-benchmark average from $62.99\%$ to $70.41\%$ (\gain{+7.42}\,pp). Overall, harnesses evolved on a single backbone consistently improve aggregate performance across two additional model families without further evolution.

\subsection{Train-time Harness Internalization}
\label{sec:exp-track-b}

\subsubsection{Settings}
\label{sec:exp-train-settings}

\paragraph{Student model and training conditions.}
Every student starts from Qwen3.6-27B and trains via the identical SFT recipe in \Cref{sec:method-internalization} across all training conditions. Across all train-time data collection, both static and evolved trajectories are generated by the same teacher backbone $p_\theta$ (\textbf{DeepSeek-V4.1-Flash-1017}), which also drives the Auto-Harness Loop, collected primarily over two mainstream base harnesses---ReAct and Codex---with a subset of tasks running both base harnesses for the static baseline to supplement data scale (\Cref{sec:exp-galaxy-audit}). To save rollout compute during large-scale training-data collection, we omit the optional post-pass refinement round (\Cref{sec:method-gae}) and terminate each evolution chain immediately upon its first clean full-score run ($r = 1$), yielding a valid passing trajectory $\tau^*$ ready for SFT internalization across $10{,}000+$ tasks. To separate pure task scaling from task-by-harness scaling, we compare four conditions:
\begin{itemize}[leftmargin=1.4em,itemsep=2pt,topsep=2pt]
    \item \textbf{Base Model:} the initial Qwen3.6-27B checkpoint before SFT.
    \item \textbf{Task Galaxy (Static Pass@4):} static base-harness trajectories passing within four valid attempts---representing pure task scaling without per-task harness evolution.
    \item \textbf{Task $\times$ Harness Galaxy (Full):} evolved RSI-Galaxy trajectories across both shared tasks and recovered $0/4$ hard tasks, capturing full task-by-harness scaling.
    \item \textbf{Task $\times$ Harness Galaxy (Hybrid):} combining Task Galaxy (Static Pass@4) trajectories with evolved trajectories from $0/4$ hard tasks recovered exclusively by evolution to isolate hard-task coverage gains.
\end{itemize}

\paragraph{Evaluation protocol.}
At evaluation, every internally evaluated model (every unmarked entry in \Cref{tab:track-b}) runs under each benchmark's unified in-house evaluation harness with identical tools, skill condition, scoring rule, and inference budget, receiving neither task-specific collection harnesses nor evolution history. We evaluate across three public benchmarks: MCPMark Verified~\citep{wu2025mcpmark} (127 tasks, full-pass accuracy), AutomationBench~\citep{shepard2026automationbench} (v1.0.6, \texttt{public-600}, 600 tasks under the API toolset with a 50-step cap, full-pass accuracy), and SkillsBench~\citep{li2026skillsbench} (v1.1, 87 tasks, mean score). All unmarked in-house evaluations in \Cref{tab:track-b} follow the exact same evaluation setting. For SkillsBench, all runs use the OpenCode harness with every task completing within a 3-hour per-task wall-clock limit. All formal evaluation benchmark tasks and near-duplicate workflows are strictly excluded from the training pool prior to SFT to prevent data contamination.

\subsubsection{Task and Harness Galaxy}
\label{sec:exp-galaxy-audit}

\paragraph{Corpus construction and paired collection.}
Following the automated environment and task synthesis pipeline in \Cref{sec:method-task-galaxy}, we aggregate $1{,}000+$ open-source MCP services across $12$ named service domains and construct a heterogeneous pool of $10{,}000+$ tasks (RSI-Task Galaxy) spanning single-MCP and cross-service multi-MCP workflows. Over this pool, we roll out two paired supervision sources using the same teacher model (\textbf{DeepSeek-V4.1-Flash-1017}) to contrast task scaling against task-by-harness scaling: our baseline, \textbf{Task Galaxy (Static Pass@4)}, collects the first full-score trace within up to four valid static base-harness attempts; \textbf{RSI-Galaxy} executes the per-task Auto-Harness Loop (\Cref{sec:method-loop}, $K = 5$) and exports the passing trajectory $\tau^*$ generated by its selected harness $h^*$ (\Cref{sec:method-internalization}), growing the \textbf{Task $\times$ Harness Galaxy}. Training collection uses ReAct and Codex as the primary base harnesses for both static and evolved rollouts (with a subset of tasks running both base harnesses for the static baseline to supplement data scale).

\begin{figure}[htbp]
\centering
\includegraphics[width=\linewidth]{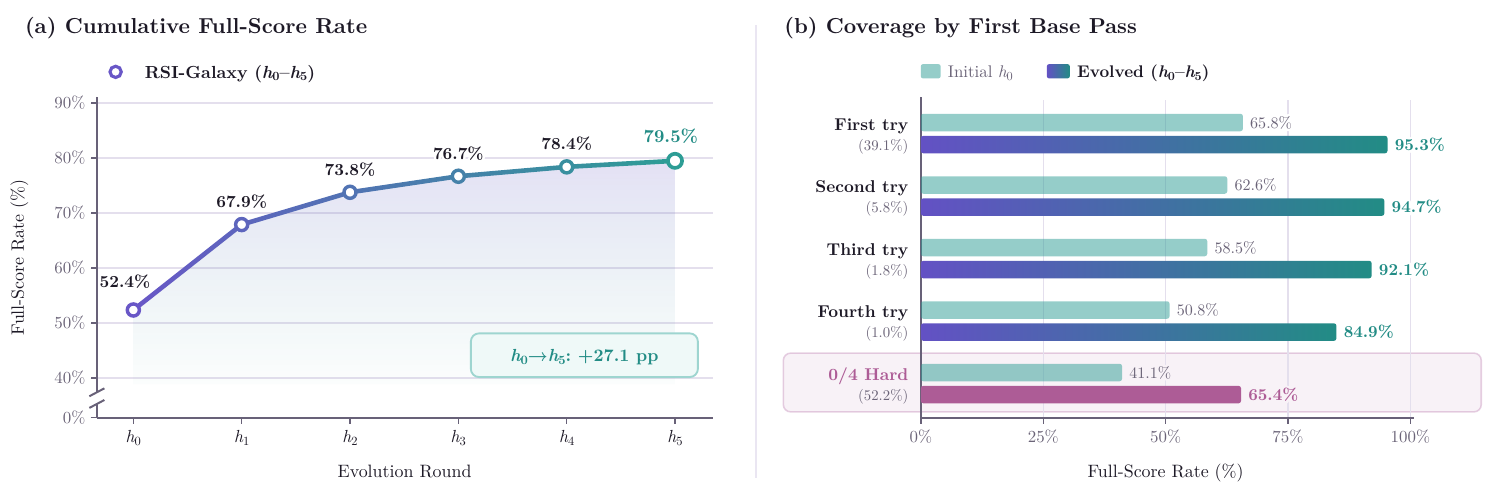}
\caption{\textbf{Full-score coverage during harness evolution across the training pool.} \textbf{(a)}~Cumulative RSI-Galaxy full-score coverage across evolution rounds ($52.4\%$ at $h_0 \to 79.5\%$ by $h_5$, $+27.1$\,pp from $h_1$--$h_5$). \textbf{(b)}~Coverage grouped by static baseline pass stratum retaining all tasks per group in both bars (including unscored-$h_0$ tasks and joint failures), lifting $0/4$ hard tasks ($52.2\%$ of the pool) from $41.1\%$ to $65.4\%$ (stratum shares sum to $99.9\%$ due to rounding; total static pass@4 is $47.8\%$).}
\label{fig:loop-yield}
\end{figure}

\paragraph{Pass-rate analysis.}
To characterize demonstration yield across the full training task pool prior to downstream trajectory filtering, \Cref{fig:loop-yield} tracks full-score coverage across evolution rounds $h_0$--$h_5$ and stratifies tasks by their static baseline pass history. Both unscored-$h_0$ runs and joint failures remain in the denominator of every group across both panels so that group-weighted $h_0$ ($52.4\%$) and $h_0$--$h_5$ ($79.5\%$) rates match identically. Across the training pool (\Cref{fig:loop-yield}a), RSI-Galaxy starts at $52.4\%$ under the generated initial harness $h_0$, jumps to $67.9\%$ at $h_1$ and $73.8\%$ at $h_2$, and reaches \gain{$79.5\%$} by $h_5$---a \gain{$+27.1$\,pp} lift from bounded trace-driven evolution ($h_1$--$h_5$), compared with $47.8\%$ static harness pass@4 over the same pool (\gain{$+31.7$\,pp}, with a $14.1:1$ RSI-only to static-only win-to-loss ratio). Stratified by static pass stratum (\Cref{fig:loop-yield}b), tasks solved by static retries on attempts 1--4 ($39.1\%$, $5.8\%$, $1.8\%$, and $1.0\%$ of the pool) achieve $84.9\%$--$95.3\%$ full-score coverage under bounded evolution (vs.\ $50.8\%$--$65.8\%$ at $h_0$). Crucially, on the $0/4$ hard stratum ($52.2\%$ of the training pool, where static retries yield zero passes), generated initial harnesses $h_0$ solve $41.1\%$ and bounded evolution ($h_1$--$h_5$) lifts coverage to \gain{$65.4\%$} (\gain{$+24.3$\,pp}).

\paragraph{Execution efficiency analysis.}
For each matched task solved by both methods in \Cref{fig:loop-yield}, we select the first successful Static Harness trace and the first successful RSI-Galaxy revision from $h_0$ through $h_5$ (\Cref{tab:efficiency}, excluding failed retries and evolution overhead), summing all windows within each selected trajectory. RSI-Galaxy uses fewer assistant turns on $75.6\%$ of matched tasks, cutting median turns from $40$ to $24$ (\gain{$40.0\%$ lower}, \gain{$1.67\times$} fewer) and mean turns from $44.9$ to $26.7$ (\gain{$40.6\%$ lower}, \gain{$1.68\times$} fewer; trajectories exceeding $120$ turns drop from $1.7\%$ to $0.2\%$). Tool calls fall from $85$ to $69$ in median (\gain{$18.8\%$ lower}) and $100.3$ to $88.3$ in mean (\gain{$11.9\%$ lower}; lower on $58.1\%$ of matched tasks), while SFT trajectory length falls from $155.9\text{k}$ to $126.6\text{k}$ tokens in median (\gain{$18.8\%$ lower}) and $165.7\text{k}$ to $154.6\text{k}$ in mean (\gain{$6.7\%$ lower}; shorter on $56.2\%$ of matched tasks). Overall, per-task evolution both expands hard-task solvability and produces consistently more concise supervision in both median and mean across common successes.

\begin{table}[!t]
\centering
\caption{\textbf{Paired execution efficiency of first successful trajectories.} Comparison of first passing Static Harness vs.\ RSI-Galaxy traces across matched joint-pass tasks in the training pool (excluding prior failed retries and evolution overhead).}
\label{tab:efficiency}
\footnotesize
\renewcommand{\arraystretch}{1.16}
\setlength{\tabcolsep}{3.5pt}
\begin{tabularx}{\linewidth}{>{\raggedright\arraybackslash}Xccc>{\hspace{0.45em}}ccc>{\hspace{0.45em}}c}
\toprule
 & \multicolumn{3}{c}{\textbf{Median}} & \multicolumn{3}{c}{\hspace{0.45em}\textbf{Mean}} & \textbf{Lower} \\
\cmidrule(lr){2-4}\cmidrule(l{0.65em}r){5-7}
\textbf{Efficiency Metric} & \textbf{Static} & \textbf{RSI-Galaxy} & $\boldsymbol{\Delta}$ & \textbf{Static} & \textbf{RSI-Galaxy} & $\boldsymbol{\Delta}$ & \textcolor{GalaxyMuted}{\scriptsize(\% Tasks)} \\
\midrule
SFT Trajectory Length (tokens) & 155.9k & \textbf{126.6k} & \gain{$-$18.8\%} & 165.7k & \textbf{154.6k} & \gain{$-$6.7\%} & 56.2\% \\
Assistant Turns per Task & 40 & \textbf{24} & \gain{$-$40.0\%} & 44.9 & \textbf{26.7} & \gain{$-$40.6\%} & 75.6\% \\
Tool Calls per Task & 85 & \textbf{69} & \gain{$-$18.8\%} & 100.3 & \textbf{88.3} & \gain{$-$11.9\%} & 58.1\% \\
\bottomrule
\end{tabularx}
\vspace{3pt}
\begin{minipage}{\linewidth}
\scriptsize\color{GalaxyMuted}
Each side selects the first full-score trajectory and sums all context windows. $\Delta = (\text{RSI-Galaxy} - \text{Static}) / \text{Static}$ from unrounded values (assistant turns drop $1.67\times$ in median and $1.68\times$ in mean). Lower (\% Tasks) counts strict decreases with ties in the denominator. Trajectories exceeding $120$ turns drop from $1.7\%$ to $0.2\%$.
\end{minipage}
\end{table}

\paragraph{Training data.}
Across this full $10{,}000+$-task training pool, we construct the three SFT conditions in \Cref{sec:exp-train-settings} via quality cleaning and context-window export (dropping windows above the $262\text{k}$ training cap). At $64$ unpacked context windows per optimizer step, one training epoch corresponds to $120$ steps for Static Pass@4 (where a subset of tasks retains passing traces from both ReAct and Codex base harnesses to supplement data scale), $149$ steps for Full, and $184$ steps for Hybrid. For fair comparison, we truncate overall evaluation at Step~150 to align with Full's $149$-step one-epoch budget (\Cref{sec:exp-ablations}).

\subsubsection{Harness Internalization}
\label{sec:exp-train-main}

\Cref{tab:track-b} evaluates our controlled Qwen3.6-27B internalization arms (Base, Static Pass@4, Full, and Hybrid) under native evaluation harnesses once task-specific collection harnesses are stripped away, alongside external 27--35B environment synthesis and evolution models (CompoWorld-35B-A3B~\citep{yang2026compoworld}, Skill2Env-35B-A3B~\citep{xu2026skill2env}, LegoEnv-27B-GRPO~\citep{jiang2026legoenv}, and ZGCM-1.5-27B~\citep{guan2026zgcm}), other 27--35B open-weight models (Qwen3.8-27B, AREX-2-27B~\citep{qian2026arex2}, and Nanbeige4.3-33B~\citep{nanbeige2026nanbeige43}), frontier closed-source flagships, and selected $>$200B open-source models included for reference. For each trained arm we report its strongest evaluated checkpoint (Step~60 for Task Galaxy (Static Pass@4), where MCPMark peaks before declining by Step~120; Step~149 for Full; and Step~150 for Hybrid, truncated to match Full's 149-step one-epoch horizon); exact step-matched training trajectories and mechanistic internalization analyses follow in \Cref{sec:exp-ablations}. Two main findings emerge:

\begin{table}[!t]
\centering
\caption{\textbf{Train-time harness internalization on Qwen3.6-27B.} Closed-source models, open-source models above 200B, and external 27--35B models are included for reference. \textbf{Avg.} is the mean of the three benchmark scores. Superscripts mark external sources (and $\dag$ marks averages combining externally reported scores); all unmarked scores are evaluated in-house under identical settings. \textbf{Bold} marks the best score per column within our controlled Qwen3.6-27B comparison (Base, Static Pass@4, Full, and Hybrid).}
\label{tab:track-b}
\small
\renewcommand{\arraystretch}{1.09}
\setlength{\tabcolsep}{6.0pt}
\begin{tabularx}{\linewidth}{>{\raggedright\arraybackslash}Xcccc}
\toprule
\multirow{2}{*}{\textbf{Model}} & \textbf{MCPMark} & \multirow{2}{*}{\textbf{SkillsBench}} & \multirow{2}{*}{\textbf{AutomationBench}} & \multirow{2}{*}{\textbf{Avg.}} \\
 & \textbf{Verified} & & & \\
\midrule
\multicolumn{5}{l}{\textcolor{GalaxyMuted}{\textbf{Frontier Closed-Source Models}}} \\
GPT-5.4 & -- & 51.70\rlap{\kern.1em\textsuperscript{\textcolor{GalaxyDeep}{\textbf{C}}}} & 27.67\rlap{\kern.1em\textsuperscript{\textcolor{GalaxyDeep}{\textbf{C}}}} & -- \\
Claude Opus 4.6 & -- & 50.20\rlap{\kern.1em\textsuperscript{\textcolor{GalaxyDeep}{\textbf{C}}}} & 25.50\rlap{\kern.1em\textsuperscript{\textcolor{GalaxyDeep}{\textbf{C}}}} & -- \\
Gemini-3.1 Pro & -- & 60.80\rlap{\kern.1em\textsuperscript{\textcolor{GalaxyDeep}{\textbf{S}}}} & 28.20\rlap{\kern.1em\textsuperscript{\textcolor{GalaxyDeep}{\textbf{S}}}} & -- \\
\midrule
\multicolumn{5}{l}{\textcolor{GalaxyMuted}{\textbf{Open-Source Models ($>$200B)}}} \\
DeepSeek-V4-Pro & 71.70\rlap{\kern.1em\textsuperscript{\textcolor{GalaxyDeep}{\textbf{L}}}} & 50.10\rlap{\kern.1em\textsuperscript{\textcolor{GalaxyDeep}{\textbf{B}}}} & 26.30\rlap{\kern.1em\textsuperscript{\textcolor{GalaxyDeep}{\textbf{L}}}} & 49.37\rlap{\kern.1em\textsuperscript{\textcolor{GalaxyDeep}{\textbf{\dag}}}} \\
DeepSeek-V4.1-Flash & 66.10\rlap{\kern.1em\textsuperscript{\textcolor{GalaxyDeep}{\textbf{L}}}} & 69.80\rlap{\kern.1em\textsuperscript{\textcolor{GalaxyDeep}{\textbf{V}}}} & 51.20\rlap{\kern.1em\textsuperscript{\textcolor{GalaxyDeep}{\textbf{L}}}} & 62.37\rlap{\kern.1em\textsuperscript{\textcolor{GalaxyDeep}{\textbf{\dag}}}} \\
GLM-5.3-Flash & 83.50\rlap{\kern.1em\textsuperscript{\textcolor{GalaxyDeep}{\textbf{L}}}} & 40.16\rlap{\kern.1em\textsuperscript{\textcolor{GalaxyDeep}{\textbf{V}}}} & 47.50\rlap{\kern.1em\textsuperscript{\textcolor{GalaxyDeep}{\textbf{L}}}} & 57.05\rlap{\kern.1em\textsuperscript{\textcolor{GalaxyDeep}{\textbf{\dag}}}} \\
GLM-5.2 & 70.10\rlap{\kern.1em\textsuperscript{\textcolor{GalaxyDeep}{\textbf{L}}}} & 62.10\rlap{\kern.1em\textsuperscript{\textcolor{GalaxyDeep}{\textbf{S}}}} & 26.30\rlap{\kern.1em\textsuperscript{\textcolor{GalaxyDeep}{\textbf{S}}}} & 52.83\rlap{\kern.1em\textsuperscript{\textcolor{GalaxyDeep}{\textbf{\dag}}}} \\
Kimi-K2.6 & 72.70\rlap{\kern.1em\textsuperscript{\textcolor{GalaxyDeep}{\textbf{L}}}} & 54.00\rlap{\kern.1em\textsuperscript{\textcolor{GalaxyDeep}{\textbf{C,S}}}} & 26.30\rlap{\kern.1em\textsuperscript{\textcolor{GalaxyDeep}{\textbf{S}}}} & 51.00\rlap{\kern.1em\textsuperscript{\textcolor{GalaxyDeep}{\textbf{\dag}}}} \\
HY-3 & 73.20\rlap{\kern.1em\textsuperscript{\textcolor{GalaxyDeep}{\textbf{L}}}} & 55.90\rlap{\kern.1em\textsuperscript{\textcolor{GalaxyDeep}{\textbf{B}}}} & 13.20\rlap{\kern.1em\textsuperscript{\textcolor{GalaxyDeep}{\textbf{L}}}} & 47.43\rlap{\kern.1em\textsuperscript{\textcolor{GalaxyDeep}{\textbf{\dag}}}} \\
\midrule
\multicolumn{5}{l}{\textcolor{GalaxyDeep}{\textbf{Environment Synthesis and Evolution Methods (27--35B)}}} \\
CompoWorld-35B-A3B & 65.35 & 47.71\rlap{\kern.1em\textsuperscript{\textcolor{GalaxyDeep}{\textbf{C}}}} & 32.33\rlap{\kern.1em\textsuperscript{\textcolor{GalaxyDeep}{\textbf{C}}}} & 48.46\rlap{\kern.1em\textsuperscript{\textcolor{GalaxyDeep}{\textbf{\dag}}}} \\
Skill2Env-35B-A3B & 62.99 & 46.90\rlap{\kern.1em\textsuperscript{\textcolor{GalaxyDeep}{\textbf{S}}}} & 17.70\rlap{\kern.1em\textsuperscript{\textcolor{GalaxyDeep}{\textbf{S}}}} & 42.53\rlap{\kern.1em\textsuperscript{\textcolor{GalaxyDeep}{\textbf{\dag}}}} \\
LegoEnv-27B-GRPO & 77.60\rlap{\kern.1em\textsuperscript{\textcolor{GalaxyDeep}{\textbf{L}}}} & 58.17 & 40.30\rlap{\kern.1em\textsuperscript{\textcolor{GalaxyDeep}{\textbf{L}}}} & 58.69\rlap{\kern.1em\textsuperscript{\textcolor{GalaxyDeep}{\textbf{\dag}}}} \\
ZGCM-1.5-27B & 83.46 & 51.82\rlap{\kern.1em\textsuperscript{\textcolor{GalaxyDeep}{\textbf{Z}}}} & 50.08\rlap{\kern.1em\textsuperscript{\textcolor{GalaxyDeep}{\textbf{Z}}}} & 61.79\rlap{\kern.1em\textsuperscript{\textcolor{GalaxyDeep}{\textbf{\dag}}}} \\
\midrule
\multicolumn{5}{l}{\textcolor{GalaxyDeep}{\textbf{Other Open-Weight Models (27--35B)}}} \\
Qwen3.6-27B & 58.27 & 40.37 & 14.17 & 37.60 \\
Qwen3.8-27B & 74.80 & 60.46 & 36.33 & 57.20 \\
AREX-2-27B & 70.87 & 39.54\rlap{\kern.1em\textsuperscript{\textcolor{GalaxyDeep}{\textbf{Z}}}} & 32.17\rlap{\kern.1em\textsuperscript{\textcolor{GalaxyDeep}{\textbf{Z}}}} & 47.53\rlap{\kern.1em\textsuperscript{\textcolor{GalaxyDeep}{\textbf{\dag}}}} \\
Nanbeige4.3-33B & 66.14 & 43.79\rlap{\kern.1em\textsuperscript{\textcolor{GalaxyDeep}{\textbf{Z}}}} & 56.33\rlap{\kern.1em\textsuperscript{\textcolor{GalaxyDeep}{\textbf{Z}}}} & 55.42\rlap{\kern.1em\textsuperscript{\textcolor{GalaxyDeep}{\textbf{\dag}}}} \\
\midrule
\galaxyrow \multicolumn{5}{>{\columncolor{GalaxyWash}}l}{\textcolor{GalaxyDeep}{\textbf{Ours (Base: Qwen3.6-27B)}}} \\
\galaxyrow Task Galaxy (Static Pass@4) & 73.23 & 49.26 & 47.17 & 56.55 \\
\galaxyrowstrong Task $\times$ Harness Galaxy (Full) & 77.95 & 57.83 & 47.17 & 60.98 \\
\galaxyrowstrong \textbf{Task $\times$ Harness Galaxy (Hybrid)} & \textbf{79.53} & \textbf{62.92} & \textbf{52.33} & \textbf{64.93} \\
\bottomrule
\end{tabularx}
\vspace{3pt}
\begin{minipage}{\linewidth}
\scriptsize\color{GalaxyMuted}
C = CompoWorld, S = Skill2Env, L = LegoEnv (Table~1), Z = ZGCM, B = SkillsBench leaderboard, V = Vals AI. Sizes refer to total parameters. Superscripted entries are taken from external reports; \textsuperscript{\textcolor{GalaxyDeep}{\textbf{\dag}}} marks averages combining externally reported scores across heterogeneous harnesses and settings; all unmarked entries are our own in-house evaluations under a unified setting per benchmark. Internal gains (pp) use unrounded values; dashes mark missing data or incomplete averages.
\end{minipage}
\end{table}

\paragraph{Controlled internalization gains over Qwen3.6-27B and pure task scaling.}
Within our controlled Qwen3.6-27B comparison, SFT on the RSI-Galaxy corpus produces substantial gains across every benchmark, and both Task $\times$ Harness Galaxy arms decisively outperform Task Galaxy (Static Pass@4) even at its peak checkpoint. Across the three full benchmarks, the macro average rises from $37.60$ (Base Qwen3.6-27B) to $56.55$ (Static Pass@4, \gain{+18.95}\,pp over Base), $60.98$ (Full, \gain{+4.43}\,pp over Static; \gain{+23.38}\,pp over Base), and \gain{64.93} (Hybrid, \gain{+8.37}\,pp over Static; \gain{+27.33}\,pp over Base). Hybrid improves upon Static Pass@4 across every column of \Cref{tab:track-b}: \gain{79.53} on MCPMark Verified (\gain{+6.30}\,pp over Static; \gain{+21.26}\,pp over Base), \gain{62.92} on SkillsBench (\gain{+13.66}\,pp over Static; \gain{+22.55}\,pp over Base), and \gain{52.33} on AutomationBench (\gain{+5.17}\,pp over Static; \gain{+38.17}\,pp over Base). Full likewise surpasses Static Pass@4 on MCPMark Verified ($77.95$, \gain{+4.72}\,pp) and SkillsBench ($57.83$, \gain{+8.56}\,pp) while matching AutomationBench ($47.17$, \gain{+33.00}\,pp over Base). Placed alongside external systems in \Cref{tab:track-b} for context, internalizing evolved trajectories lifts Qwen3.6-27B well above the stronger same-family Qwen3.8-27B evaluated under our identical in-house protocol ($64.93$ vs.\ $57.20$, $+7.73$\,pp) and places it competitively alongside the listed 27--35B environment-scaling models, frontier closed-source flagships, and selected $>$200B open-source reference scores (whose superscripted external entries reflect their respective published harnesses and evaluation protocols, distinct from our in-house \Cref{fig:testtime-main} and \Cref{fig:testtime-transfer} setups).

\paragraph{Complementary strengths of Hybrid and Full mixtures.}
Comparing Hybrid and Full reveals a clear structural contrast. Retaining static base-harness trajectories on shared tasks while injecting evolved traces exclusively for $0/4$ hard tasks (Hybrid) preserves familiar multi-turn recovery patterns while expanding supervision into hard workflows static sampling never reaches, yielding the highest scores on MCPMark Verified ($79.53$, $+1.57$\,pp over Full), SkillsBench ($62.92$, $+5.09$\,pp), and AutomationBench ($52.33$, $+5.17$\,pp). Conversely, replacing all static traces with compact evolved trajectories (Full) internalizes the sharpest test-time execution compression across matched solved tasks (cutting MCPMark turns by $-20.0\%$ and compactions by $-55.0\%$, and AutomationBench input tokens by $-29.3\%$); we unpack these efficiency and interface trade-offs in \Cref{sec:exp-ablations}.

\subsubsection{Internalization Analysis}
\label{sec:exp-ablations}

Beyond aggregate benchmark scores in \Cref{tab:track-b}, we examine \textbf{how} per-task harness evolution reshapes the internalized student across all $814$ held-out evaluation rollouts (AutomationBench~$600$, MCPMark~$127$, and SkillsBench~$87$), analyzing four dimensions: where gains originate, how training scales at matched gradient steps, whether evolved execution conciseness transfers to test time, and how problem-solving patterns change inside model weights.

\begin{figure}[!t]
\centering
\includegraphics[width=\linewidth]{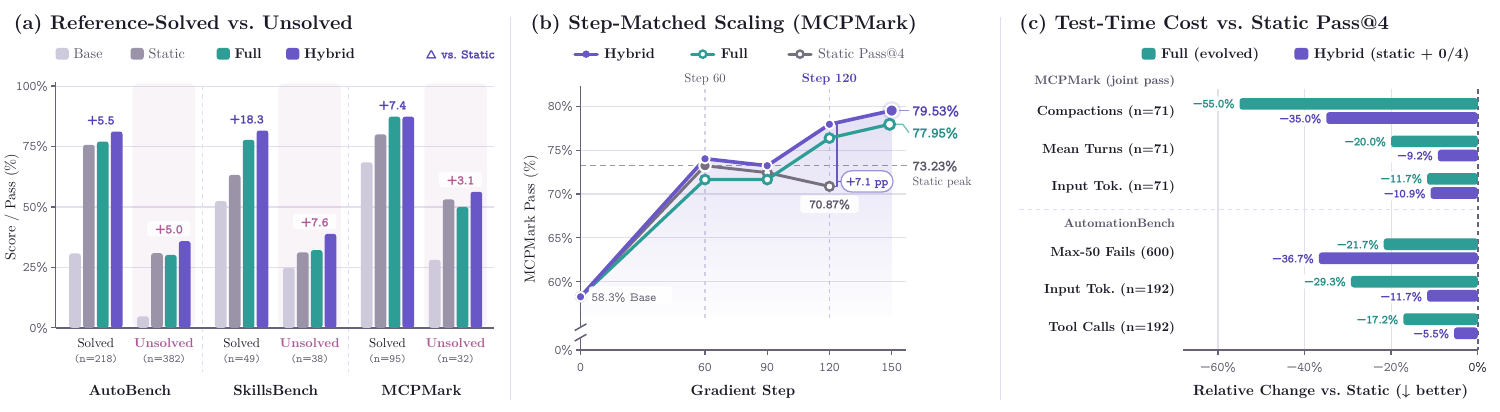}
\caption{\textbf{Internalization capability breakdown, step-matched scaling, and test-time efficiency.} \textbf{(a)}~Scores partitioned into Reference-Solved and Reference-Unsolved strata by a single Qwen3.8-27B rollout across all three benchmarks (annotations: Hybrid gain over Static Pass@4, pp). \textbf{(b)}~Step-matched MCPMark training dynamics under identical global batch size ($64$ unpacked context windows) and cosine decay hyperparameters. \textbf{(c)}~Relative test-time cost change vs.\ Static Pass@4 on matched three-way joint-pass tasks (MCPMark~$n=71$; AutomationBench~$n=192$) and all-$600$ max-$50$ failures.}
\label{fig:train-scaling}
\end{figure}

\paragraph{Where gains come from: reference-unsolved recovery and complete-solution conversion.}
\Cref{fig:train-scaling}a partitions AutomationBench, SkillsBench, and MCPMark using a single Qwen3.8-27B rollout into \textbf{Reference-Solved} (passed) and \textbf{Reference-Unsolved} (missed) strata. Pure-evolved Full surpasses Static Pass@4 on all three Reference-Solved strata (AutomationBench $77.06\%$ vs.\ $75.69\%$, SkillsBench $77.76\%$ vs.\ $63.27\%$, and MCPMark $87.37\%$ vs.\ $80.00\%$) and lifts SkillsBench Reference-Unsolved ($32.13\%$ vs.\ $31.21\%$), while sitting slightly below Static on AutomationBench Reference-Unsolved ($30.10\%$ vs.\ $30.89\%$, $3$ tasks, reflecting the \texttt{api\_fetch} interface over-specialization analyzed below) and small-denominator MCPMark Reference-Unsolved ($50.00\%$ vs.\ $53.12\%$, $1$ of $32$ tasks). Hybrid resolves this trade-off and outperforms both Static Pass@4 and Full across all six strata, unlocking substantial recovery on Reference-Unsolved tasks across AutomationBench ($4.71\% \to 30.89\% \to$ \gain{35.86\%}, \gain{+4.97}\,pp over Static), SkillsBench ($24.84\% \to 31.21\% \to$ \gain{38.85\%}, \gain{+7.64}\,pp), and MCPMark ($28.12\% \to 53.12\% \to$ \gain{56.25\%}, \gain{+3.13}\,pp) while simultaneously widening Reference-Solved margins ($+5.50$, $+18.32$, and $+7.37$\,pp). On SkillsBench~v1.1 under OpenCode, improvements stem from converting zero-score failures ($56.3\% \to 50.6\% \to 40.2\% \to 35.6\%$) directly into full-score ($1.0$) completions ($35.6\% \to 47.1\% \to 55.2\% \to$ \gain{59.8\%}, exceeding Qwen3.8-27B's $56.3\%$), with pairwise better-to-worse flips of $3.17:1$ vs.\ Static Pass@4 ($+19/-6$) and $4.67:1$ vs.\ Base ($+28/-6$). Across benchmarks, Hybrid beats Base $15.3:1$ on AutomationBench ($+245/-16$; $1.57:1$ vs.\ Static Pass@4, $+85/-54$) and $4.38:1$ on MCPMark ($+35/-8$; $1.73:1$ vs.\ Static Pass@4, $+19/-11$).

\paragraph{Step-matched training dynamics.}
All three SFT arms train for one epoch with unpacked, length-grouped batches of $64$ context windows per optimizer step ($262\text{k}$ context cap, dropping longer windows, no sequence packing) under the same cosine learning-rate hyperparameters ($3\times 10^{-6} \to 3\times 10^{-7}$, $8\%$ warmup, horizon-scaled to each corpus's epoch length), yielding the one-epoch horizons detailed in \Cref{sec:exp-galaxy-audit} ($120$ steps for Static Pass@4, $149$ steps for Full, and $184$ steps for Hybrid). Rather than evaluating Hybrid at the end of its longer $184$-step epoch, we truncate Hybrid evaluation at Step~150---closely matching Full's $149$-step one-epoch budget---for a fair comparison that does not rely on extra optimization steps beyond Full. In addition, because one-epoch horizons differ across arms, \Cref{fig:train-scaling}b compares checkpoints at matched gradient steps on MCPMark. All three arms surge over the first $60$ steps ($58.27\% \to 71.65\%$--$74.02\%$). Past Step~60, Static Pass@4 peaks at Step~60 ($73.23\%$) and degrades through Step~90 ($72.44\%$) to Step~120 ($70.87\%$, \drop{-2.36}\,pp), saturating on repetitive static trajectories. In contrast, after a slight one-task dip at Step~90 ($74.02\% \to 73.23\%$), Hybrid surges at step-matched Step~120 (equal context windows and optimizer updates across all three arms) to \gain{77.95\%} (\gain{+7.09}\,pp vs.\ Static) while Full climbs to \gain{76.38\%} (\gain{+5.51}\,pp), advancing further to \gain{79.53\%} (Step~150) and $77.95\%$ (Step~149). Beyond MCPMark, Full across Steps~60$\to$120$\to$149 climbs steadily on AutomationBench ($44.00\% \to 44.33\% \to 47.17\%$), while on all $87$ SkillsBench (OpenCode) tasks it achieves $58.86$ at Step~120 and $57.83$ at Step~149 (\drop{-1.03}). Thus, the core advantage---already established at Step~120 under equal optimizer updates and context-window budget, even alongside horizon-scaled cosine decay---stems from trajectory diversity and hard-task supervision delaying early saturation rather than extra updates alone.

\paragraph{Test-time execution efficiency: evolved conciseness transfers into weights.}
Whereas \Cref{tab:efficiency} measured trajectory compression during \textbf{training} data collection, \Cref{fig:train-scaling}c tests whether the student model internalizes this efficiency at \textbf{test time}. Relative to Base (Qwen3.6-27B)---whose short trajectories ($20.8$ mean turns, $0.53\text{M}$ median input tokens, and $35$ compactions across all MCPMark tasks; $21.2$ mean steps, $34.5$ tool calls, $0.23\text{M}$ median input tokens, and $26$ max-$50$ exhaustions across all AutomationBench tasks) reflect frequent premature halting ($81.5\%$ of AutomationBench) at much lower accuracy ($58.3\%$ / $14.2\%$)---standard SFT on static traces (Static Pass@4) unlocks substantial accuracy gains at the cost of heavy trajectory inflation (nearly doubling MCPMark mean turns to $40.2$ and compactions to $94$, while lifting AutomationBench tool calls to $81.1$ and max-$50$ exhaustions to $60$; even on matched four-way joint-pass tasks, Static Pass@4 takes $1.68\times$ more MCPMark turns and $1.91\times$ more AutomationBench steps than Base). Evolving compact demonstrations mitigates this SFT verbosity tax without sacrificing accuracy. On matched three-way joint-pass MCPMark tasks ($n=71$), Full reduces mean turns by \gain{-20.0\%} ($32.5 \to 26.0$), median output tokens by $-16.3\%$ ($28.5\text{k} \to 23.8\text{k}$), median input tokens by $-11.7\%$ ($1.42\text{M} \to 1.25\text{M}$), and context-window compactions by \gain{-55.0\%} ($20 \to 9$; across all $127$ tasks, $94 \to 65$, $-30.9\%$; on four-way joint-pass tasks, $n=50$, both Full and Hybrid bring compactions back down to Base's $4$ events vs.\ $11$ for Static); Hybrid simultaneously achieves the highest accuracy ($79.53\%$) while cutting mean turns ($-9.2\%$), input tokens ($-10.9\%$), and compactions ($-35.0\%$). On matched three-way joint-pass AutomationBench tasks ($n=192$), Full similarly cuts mean steps by $-12.0\%$ ($30.5 \to 26.9$), mean tool calls by \gain{-17.2\%} ($71.6 \to 59.3$), median output tokens by $-22.5\%$ ($29.6\text{k} \to 22.9\text{k}$), and median cumulative input tokens by \gain{-29.3\%} ($1.38\text{M} \to 0.98\text{M}$), while Hybrid delivers $+5.17$\,pp higher accuracy alongside fewer tool calls ($-5.5\%$), fewer input tokens ($-11.7\%$), and \gain{-36.7\%} fewer $50$-step budget-exhaustion failures across all $600$ tasks ($60 \to 38$). Evolved trajectory discipline therefore persists inside model weights even after all task-specific harnesses are removed.

\begin{figure}[!t]
\centering
\includegraphics[width=\linewidth]{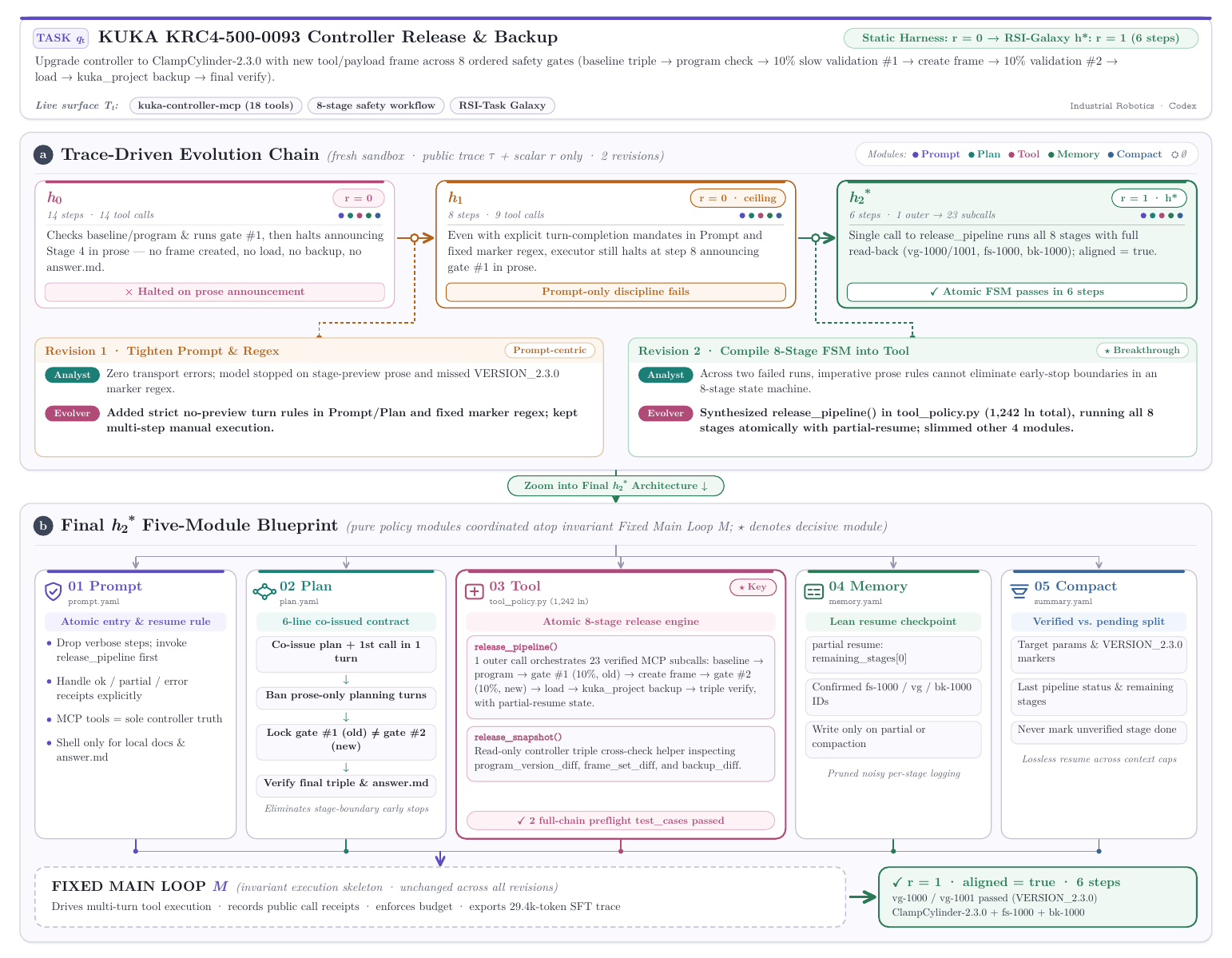}
\caption{\textbf{Single-case walkthrough (\texttt{KUKA KRC4-500-0093}).} \textbf{(a)}~Evolution chain: prompt-only $h_0, h_1$ halt early in prose ($r=0$), while $h_2$ ($h^*$) compiles the 8-stage safety workflow into an atomic \texttt{Tool} helper ($r=1$, 6 steps). \textbf{(b)}~Final $h^*$ five-module blueprint atop the Fixed Main Loop $\mathcal{M}$ (additional cases in Appendix~\ref{app:evo-cases}).}
\label{fig:case-kuka-single}
\end{figure}

\paragraph{Behavioral pattern shifts and the Hybrid vs.\ Full mechanism.}
To inspect how execution habits shift inside model weights---and why Hybrid outperforms Full---we audit all $600$ AutomationBench trajectories under its uniform $50$-step budget and standardized \texttt{api\_search}/\texttt{api\_fetch} interface. Base fails primarily via premature halting ($81.5\%$), performing post-write read-back checks (\texttt{GET} after final mutation) on only $18.0\%$ of write-bearing tasks, parallel batching ($\ge 2$ calls) on $41.2\%$ of tool steps, and post-error recovery on $11.8\%$ of error-bearing tasks. Static Pass@4 learns persistence, read-back verification ($84.1\%$), batching ($69.1\%$), and recovery ($47.2\%$), but overshoots into unguided repetition---pushing max-$50$ exhaustions to $10.0\%$ ($60/600$) and heavy duplicate loops ($\ge 5$ identical calls) to $13.2\%$. Full trims duplicate loops to the lowest SFT rate ($9.0\%$, $-31.6\%$ vs.\ Static) and reduces max-$50$ exhaustions to $7.8\%$, yet exposes \textbf{interface over-specialization} on \texttt{api\_fetch}: hallucinating direct MCP-style tool names on $23$ tasks ($240$ calls), which nudges its read-back ($82.2\%$), batching ($64.8\%$), and recovery ($46.1\%$) slightly below Static. Hybrid resolves both failure modes: schema hallucinations drop \gain{-94\%} ($2$ tasks, $15$ calls), post-write read-back peaks at \gain{88.6\%}, post-error recovery climbs to \gain{51.9\%} ($4.4\times$ Base), batching reaches $69.9\%$, duplicate loops ease to $12.3\%$, and max-$50$ exhaustions fall to $6.3\%$.

\subsubsection{Case Study}
\label{sec:exp-train-casestudy}

\Cref{fig:case-kuka-single} presents an audited walkthrough showing how bounded trace-driven evolution repairs failures across the five-module policy interface (four additional recovery cases appear in Appendix~\ref{app:evo-cases}).

\paragraph{Overcoming the prompt-only ceiling via \texttt{Tool} compilation (\texttt{KUKA KRC4-500-0093}).}
\Cref{fig:case-kuka-single} traces an RSI-Task Galaxy controller release task where the static harness fails ($r = 0$) on an 8-stage ordered safety workflow (baseline checks, target program check, 10\% slow validation before frame creation, frame creation, 10\% slow validation after frame creation, release load, \texttt{kuka\_project} backup, and final consistency verification). Under $h_0$, the executor completes gate~1 (Stage~3) then halts by announcing Stage~4 (frame creation) in prose ($14$ steps, $r = 0$). Revision~1 ($h_1$) tightens prompt turn-completion mandates and fixes the log-marker regex but still halts early in prose ($8$ steps, $r = 0$), showing a ceiling prompt-only edits cannot reliably fix. Revision~2 ($h_2 = h^*$) compiles the 8-stage state machine into an executable \texttt{Tool} helper (\texttt{release\_pipeline}, with live preflight \texttt{test\_cases} and \texttt{partial}-resume state) while slimming \texttt{Prompt}, \texttt{Plan}, \texttt{Memory}, and \texttt{Compact} around it. The executor finishes in $6$ steps ($1$ helper call orchestrating $23$ checked MCP subcalls, \texttt{aligned=true}, $r = 1$), exporting a $29.4\text{k}$-token SFT window; Appendix~\ref{app:evo-cases} (\Cref{fig:case-study-evo-modules}) details four additional cases (selective activation, destructive-probe guardrails, semantic edge calibration, and revision-ledger hypothesis rollback).

%% file: sections/conclusion.tex
\section{Conclusion}
\label{sec:conclusion}

We introduced \textbf{RSI-Galaxy}, reframing the agent harness from a static system constant into a task-indexed, evolvable substrate across a unified \textbf{Evolve--Scale--Internalize} paradigm for general agents. By separating an invariant Fixed Main Loop from a selectively activated five-module policy interface---\texttt{Prompt}, \texttt{Plan}, \texttt{Tool}, \texttt{Memory}, and \texttt{Compact}---bounded trace-driven evolution under scalar-only feedback lifts test-time performance across AutomationBench, MCPMark Verified, and SkillsBench on both ReAct (three-benchmark macro avg.\ $73.55\% \to$ \gain{$79.10\%$}, \gain{$+5.55$}\,pp) and Codex ($71.68\% \to$ \gain{$76.15\%$}, \gain{$+4.48$}\,pp), with the largest gains on non-Easy tasks, while frozen ReAct harnesses transfer zero-shot to unseen GLM-5.3-Flash and Qwen4-35B-A3B backbones (three-benchmark avg.\ \gain{$+5.89$}\,pp and \gain{$+7.42$}\,pp). Scaled across $1{,}000+$ open-source MCP services and $10{,}000+$ tasks, independent per-task evolution yields a combinatorially diverse RSI-Harness Galaxy (\gain{$7{,}185$} distinct five-module combinations across $7{,}245$ classified harnesses, \gain{$99.2\%$}), raises training-pool completion from $52.4\%$ at $h_0$ to \gain{$79.5\%$} (\gain{$+27.1$\,pp} across $h_1$--$h_5$, vs.\ $47.8\%$ static pass@4; recovering \gain{$65.4\%$} of $0/4$ hard cases), and cuts median assistant turns by \gain{$1.67\times$} ($40 \to 24$ on matched both-pass pairs). Internalizing these traces into Qwen3.6-27B without custom scaffolds at deployment surpasses pure task scaling across all three benchmarks---MCPMark (\gain{$79.53$} vs.\ $73.23$), AutomationBench (\gain{$52.33$} vs.\ $47.17$), and SkillsBench (\gain{$62.92$} vs.\ $49.26$; avg.\ \gain{$64.93$} vs.\ $56.55$)---while avoiding early baseline saturation at matched gradient-step budgets.

%% file: sections/appendix.tex
\section{Qualitative Case Studies Across Five Recovery Mechanisms}
\label{app:evo-cases}

\begin{figure}[!ht]
\centering
\includegraphics[width=\linewidth]{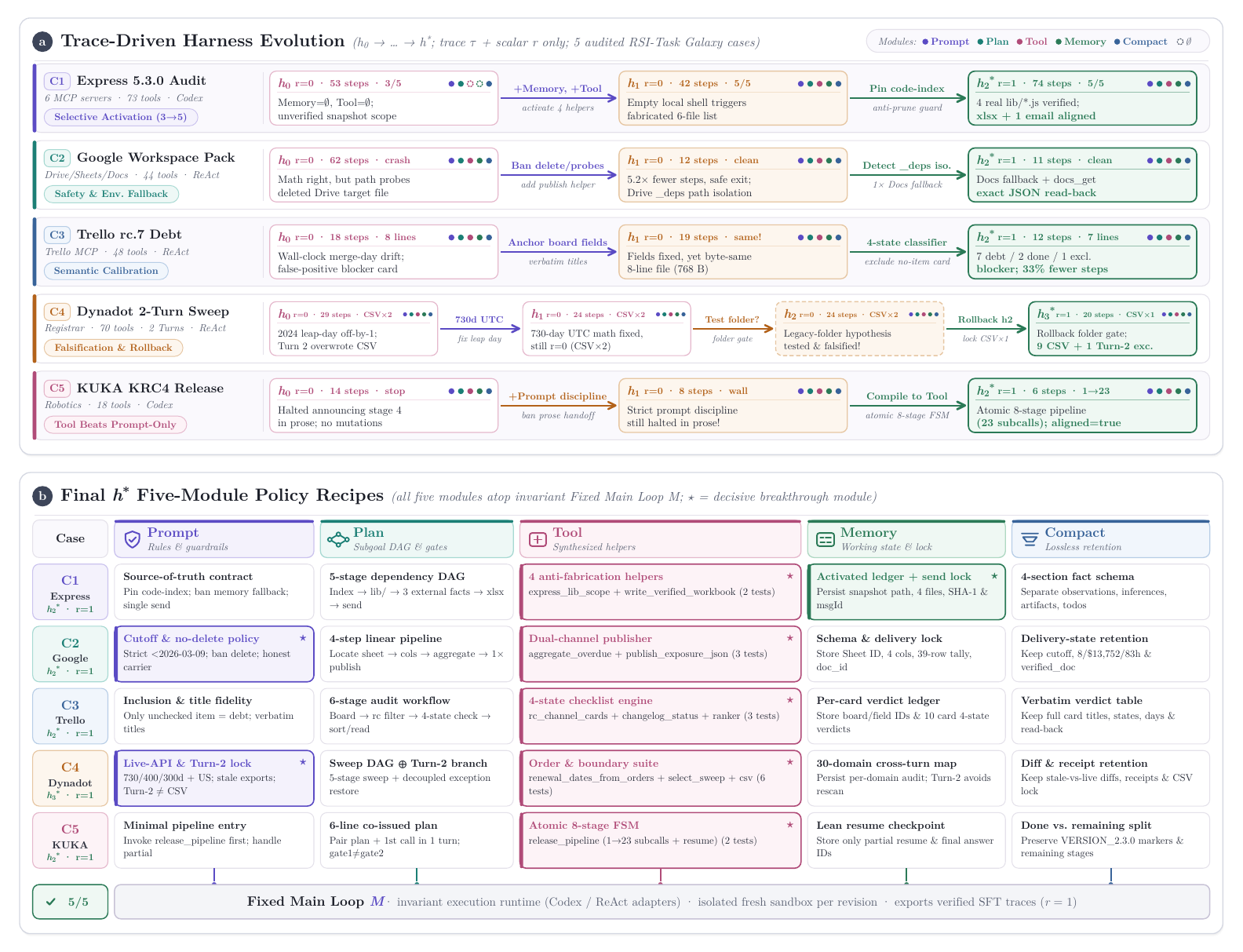}
\caption{\textbf{Five failure-to-recovery case studies.} \textbf{(a)}~Cross-round evolution chains ($h_0 \to \cdots \to h^*$) with module activation indicators ($\varnothing$: inactive) under scalar-only feedback. \textbf{(b)}~Final $h^*$ five-module recipes atop $\mathcal{M}$ ($\star$: decisive breakthrough module).}
\label{fig:case-study-evo-modules}
\end{figure}

Complementing the main-text KUKA walkthrough (\Cref{fig:case-kuka-single}), \Cref{fig:case-study-evo-modules} synthesizes five audited cases where the static baseline fails ($r = 0$) and bounded per-task evolution under scalar-only feedback recovers full score ($r = 1$). Across heterogeneous tool surfaces in the RSI-Task Galaxy (18--73 base tools spanning single-MCP, 6-server multi-MCP, two-turn dialog, and multi-stage robotics control workflows), recovery emerges from distinct, localized module breakthroughs rather than a single static template: selective module activation ($3/5 \to 5/5$) and index grounding (\texttt{C1}, Express~5.3.0), destructive-probe guardrails and environment-grounded Docs fallback (\texttt{C2}, Google Workspace, $62 \to 11$ steps), four-state checklist semantic calibration (\texttt{C3}, Trello), three-round revision-ledger hypothesis falsification and rollback across two user turns (\texttt{C4}, Dynadot, CSV writes $2 \to 1$), and atomic \texttt{Tool} state-machine compilation overcoming the prompt-only ceiling (\texttt{C5}, KUKA KRC4).

